\documentclass{article}

\usepackage[T1]{fontenc}
\usepackage{iclr2027_conference,times}

\usepackage{amsmath,amssymb,amsthm,mathtools,bm}
\newcommand{\mathbbm}[1]{\mathbf{#1}} 
\usepackage{booktabs}
\usepackage{longtable}
\usepackage{float}
\usepackage{algorithm}
\usepackage{algpseudocode}
\usepackage{enumitem}
\usepackage{graphicx}
\usepackage{needspace}
\usepackage{wrapfig}
\usepackage{placeins}

\usepackage{xcolor}
\iclrfinalcopy

\definecolor{mydarkred}{rgb}{0.6,0,0}
\definecolor{mydarkgreen}{rgb}{0,0.6,0}
\usepackage[colorlinks,
linkcolor=mydarkred,
citecolor=mydarkgreen]{hyperref}
\usepackage[nameinlink,capitalize]{cleveref}
\usepackage{multirow}

\usepackage{aliascnt}
\newtheorem{theorem}{Theorem}
\newaliascnt{proposition}{theorem}
\newtheorem{proposition}[proposition]{Proposition}
\aliascntresetthe{proposition}
\newaliascnt{corollary}{theorem}
\newtheorem{corollary}[corollary]{Corollary}
\aliascntresetthe{corollary}
\newaliascnt{lemma}{theorem}
\newtheorem{lemma}[lemma]{Lemma}
\aliascntresetthe{lemma}
\theoremstyle{definition}
\newaliascnt{definition}{theorem}
\newtheorem{definition}[definition]{Definition}
\aliascntresetthe{definition}
\newtheorem{assumption}{Assumption}
\newaliascnt{remark}{theorem}
\newtheorem{remark}[remark]{Remark}
\aliascntresetthe{remark}

\newcommand{\Pbb}{\mathbb{P}}
\newcommand{\Ebb}{\mathbb{E}}
\newcommand{\1}{\mathbbm{1}}
\newcommand{\FDR}{\ensuremath{\mathrm{FDR}}}
\newcommand{\FDP}{\ensuremath{\mathrm{FDP}}}
\newcommand{\Power}{\ensuremath{\mathrm{Power}}}
\newcommand{\crBH}{\ensuremath{\mathrm{crBH}}}

\newcommand{\Unif}{\mathrm{Unif}}

\title{\crBH{}: Conformal Top-$k$ Selection with False Discovery Rate Control}
\author{Wenbo Liao$^{1}$, Huipeng Huang$^{2}$, Qingqiao Hu$^{3}$, Hao Zeng$^{4}$,\\
\textbf{Wenguang Sun$^{5}$, Chen Jia$^{6}$, Guocheng Liao$^{7}$ \& Hongxin Wei$^{2}$\thanks{Corresponding author: Hongxin Wei (\texttt{weihx@sustech.edu.cn}).}}\\
$^{1}$The Chinese University of Hong Kong \quad $^{2}$Southern University of Science and Technology\\
$^{3}$Stony Brook University \quad $^{4}$University of Electronic Science and Technology of China\\
$^{5}$Zhejiang University \quad $^{6}$Technical University of Munich \quad $^{7}$Sun Yat-sen University}
\date{}

\hypersetup{pdfauthor={Wenbo Liao, Huipeng Huang, Qingqiao Hu, Hao Zeng, Wenguang Sun, Chen Jia, Guocheng Liao, Hongxin Wei},pdftitle={crBH: Conformal Top-k Selection with False Discovery Rate Control}}
\makeatletter
\providecommand{\theHALG@line}{\thealgorithm.\arabic{ALG@line}}
\makeatother
\providecommand{\raind}{\mathbf 1}
\providecommand{\raE}{\mathbb E}
\providecommand{\raProb}{\mathbb P}
\providecommand{\raFDR}{\operatorname{FDR}}
\providecommand{\raFDP}{\operatorname{FDP}}

\providecommand{\raBB}{\operatorname{BetaBinomial}}

\begin{document}
\maketitle
\begin{abstract}
How can we select candidates who belong to the top-$k$ of a test pool before observing their outcomes? Membership depends on the other candidates, and a rank in a calibration pool of a different size has no direct interpretation in the test pool. We introduce \crBH{}, which projects calibration ranks onto the test rank scale and combines the resulting weights with a trained scoring model. A Benjamini--Hochberg step-up rule uses the known fraction of items outside the top-$k$ to select candidates. We characterize the asymptotic false discovery rate (FDR) and power of \crBH{} and show why finite-sample control can fail. Under joint exchangeability, Certified-\crBH{} provides finite-sample FDR control at a cost in power. Across synthetic and real data, the tradeoff depends on ranking quality and pool size. On short ranked lists, both procedures often select no items.
\end{abstract}

\section{Introduction}

A search engine can display only a few documents for a query. A screening study can test only a fraction of the candidates in a library. In both cases, a ranking model can propose a list, but the user also needs to know how many of its entries are likely to fall outside the true top-$k$. This distinction matters in information retrieval \citep{liu2009learning}, recommendation \citep{yang2012top}, and recruitment \citep{hunkenschroer2022ai}. Even a well-trained ranker \citep{joachims2002optimizing,burges2005ranknet,burges2010lambdamart} does not by itself control this error.

We measure error by the false discovery rate (FDR), the expected fraction of selected items outside the true top-$k$, with the fraction set to zero for an empty selection. Power is the fraction of the true top-$k$ recovered, averaged over repeated samples. Selecting fewer than $k$ items can be appropriate when the evidence is weak.

Conformal selection typically compares an unobserved outcome with a specified threshold. Here the threshold is itself an unobserved order statistic of the test pool. Moreover, a calibration rank of 10 among 100 items and a test rank of 10 among 10,000 items describe very different relative positions. How can we use the former to assess membership in the latter pool's top-$k$?

We address this question using internal calibration ranks and a trained scorer. An exact combinatorial projection \citep{feller1968probability} assigns each calibration rank a probability of falling outside the top-$k$ under the projection model. The resulting weights enter score comparisons for each test item. Since exactly $k$ of the $m$ test items qualify, we can adjust the Benjamini--Hochberg procedure for the known null fraction $(m-k)/m$.

Our contributions are threefold.
\begin{itemize}
\item We derive the rank projection for both relative pool sizes and use it to construct \crBH{}.
\item We characterize the asymptotic FDR and power of \crBH{} and exhibit a finite-sample counterexample (Proposition~\ref{prop:raw-counterexample}). We give a conservative certification procedure with finite-sample FDR control under joint exchangeability.
\item We study how ranking quality, pool size, and the target fraction affect recovery. Paired comparisons with Learn-then-Test show when each approach recovers more qualifying items.
\end{itemize}

\section{Related work}
\label{sec:related-work}

\paragraph{Conformal selection.}
Conformal prediction quantifies uncertainty under exchangeability \citep{vovk2005algorithmic,shafer2008tutorial,lei2018distribution,angelopoulos2023gentle}, with extensions to adaptive prediction and risk control \citep{romano2019conformalized,romano2020classification,bates2021distribution,angelopoulos2025learn}. Conformal selection uses such ideas for FDR-controlled decisions: \citet{jin2023selection} consider outcomes above fixed user-specified levels, while related work addresses outliers and other discovery tasks \citep{bates2023outliers,marandon2024conformal}. Their fixed-threshold nulls differ from our pool-dependent top-$k$ hypotheses.

{\paragraph{Calibrated ranked-list selection and FDR inference.}
\citet{angelopoulos2023recs} use Learn-then-Test to calibrate a reliable recommendation rule from multiple fully ranked historical lists; unlike our single rank-labeled calibration pool, their calibration unit is a list. \citet{wang2024after} study testing after data-dependent screening for outcomes in a specified region, rather than unobserved membership of the realized test-pool top-$k$. \citet{liu2022btlinference} infer preference-parameter ranks from repeated pairwise comparisons under a Bradley--Terry--Luce model; our input instead consists of calibration outcome ranks and new-item features. These methods have different hypotheses, observed data and guarantee forms.}

\paragraph{Learning to rank and rank uncertainty.}
Ranking methods serve retrieval, recommendation, and search \citep{manning2008introduction,baeza2011modern,ricci2015handbook,jannach2010recommender,brin1998anatomy,croft2009search}; representative models include RankSVM, RankNet, LambdaMART, and ListNet \citep{liu2009learning,joachims2002optimizing,burges2005ranknet,burges2010lambdamart,cao2007learning}. These models optimize ordering but do not control the error rate of a selected subset. Conformal ranking methods instead provide uncertainty sets or rank coverage \citep{fermanian2025transductive,liao2026distribution}. Our primary method \crBH{} targets FDR-controlled inductive top-$k$ selection with an asymptotic characterization; Section~\ref{sec:certification} gives an optional finite-sample certificate under exchangeability.

\section{Problem setup}
\label{sec:problem-setup}

We seek a reliable subset of test items belonging to the true top-$k$. Let $\mathcal{X}$ be the feature space and $\mathcal{Y}\subseteq\mathbb{R}$ the outcome space. Our theoretical results concern $n+m$ pairs $\{(X_i,Y_i)\}_{i=1}^{n+m}$ from a joint distribution $\mathcal{P}_{XY}$ under the following assumption.

\begin{assumption}[Exchangeability]
\label{ass:exchangeability}
The underlying sequence of random variables $\{(X_i, Y_i)\}_{i=1}^{n+m}$ is jointly exchangeable, conditional on any independent training information. Outcome ties are resolved by independent uniform labels, as specified below.
\end{assumption}

Assign each outcome an iid $V^Y\sim\Unif(0,1)$, independently of observations, training information and score tie labels, and use the lexicographic order of $\widetilde Y=(Y,V^Y)$. This preserves joint exchangeability and gives a strict order almost surely. Every outcome comparison below means this augmented order; it agrees with the measured outcome order when there are no ties. With ties, the target is the resulting randomized exact test top-$k$ set.

The outcome $Y$ serves to induce the latent true ranking. Our inferential target is intrinsically rank-based: for each test item, we ask whether it belongs to the top-$k$ set relative to the other candidates in the same test pool, rather than whether its outcome exceeds a fixed numerical threshold. Consequently, the target depends on the ordering induced by $Y$, but not on its absolute numerical scale.

In applications where calibration outcomes are observed, we convert them into internal calibration ranks and retain only this rank information for the conformal calibration step. In applications with ordinal supervision, these ranks may be provided directly. Thus, the required calibration interface is
\begin{equation}
\label{eq:calibration-rank}
R_i^c
:=
1+\sum_{\ell=1}^n
\mathbbm{1}\{Y_\ell^c>Y_i^c\},
\qquad i\in[n],
\end{equation}
where $[n]:=\{1,\dots,n\}$ and $[m]:=\{1,\dots,m\}$. We assume access to a calibration dataset $\mathcal{D}_{\mathrm{cal}} = \{(X_i^c, R_i^c)\}_{i=1}^n$. A ranking model may be trained on independent training data. The remaining $m$ items form the test pool $\mathcal{D}_{\mathrm{test}}^X = \{X_j^t\}_{j=1}^m$, where both the true outcomes $Y_j^t$ and their induced true test ranks $\{R_j^t\}_{j=1}^m$ are unobserved at selection time.

\paragraph{Top-$k$ selection.} Fixing a target rank threshold $k$, our goal is to identify a subset of indices $\widehat{\mathcal{S}} \subseteq \{1, \dots, m\}$ from the test pool that belong to the top-$k$, corresponding to testing the hypotheses
\begin{equation}
\label{eq:topk-hypotheses}
H_{0,j}: R_j^t > k
\qquad\text{versus}\qquad
H_{1,j}: R_j^t \le k,
\qquad j\in[m].
\end{equation}
Let $\mathcal{H}_0 = \{j\in[m] : R_j^t > k\}$ denote the set of true null hypotheses. Since the test ranks form a permutation of $1,\dots,m$, $|\mathcal{H}_0|=m-k$.
Unlike evaluating outcomes against a static threshold, determining top-$k$ membership is fundamentally a relative, pool-dependent rank event. Consequently, standard conformal inference tools cannot be directly applied to test these hypotheses.

We aim to identify the subset $\widehat{\mathcal{S}}$ such that the false discovery rate (FDR) is controlled at a user-specified target level $\alpha \in (0,1)$:
\begin{equation}
    \mathrm{FDR} = \mathbb{E}\left[ \frac{|\widehat{\mathcal{S}} \cap \mathcal{H}_0|}{\max(|\widehat{\mathcal{S}}|, 1)} \right] \le \alpha,
\end{equation}
where the quantity inside the expectation is the false discovery proportion (FDP), representing the fraction of non-top-$k$ items mistakenly included in the selected set. The FDR is the expected fraction of selected items that do not belong to the true test top-$k$ set.

\begin{remark}[Rank invariance]
For any strictly increasing function $h$, replacing every latent outcome $Y$ by $h(Y)$ leaves the induced calibration and test ranks unchanged. Consequently, {the top-$k$ hypotheses and the FDR and power targets are invariant to strictly increasing transformations of the outcome scale; this property is defined independently of the selection algorithm.}
\end{remark}

Since an excessively low FDR can be trivially achieved by selecting very few items, it is also important to evaluate whether a method selects an adequate number of true top-$k$ items. This aspect is quantified by the metric power:
\begin{equation}
    \mathrm{Power} = \frac{1}{k} \mathbb{E}\left[ |\widehat{\mathcal{S}} \setminus \mathcal{H}_0| \right].
\end{equation}
Subject to FDR control, power measures the ability of the procedure to recover true top-$k$ items.

For $\pi=(m-k)/m$, selecting all test items has deterministic FDP $\pi$. Thus the branch $\alpha\ge\pi$ is immediately valid, including $k=m$. The nontrivial method and certification branches use $\alpha<\pi$.

\section{Method}
\label{sec:method}

Fixed-threshold conformal selection rules \citep{bates2021distribution, jin2023selection, marandon2024conformal} are not directly applicable to pool-dependent top-$k$ membership. We map calibration ranks into test rank space and use the projected null weights in \crBH{} score comparisons.

{We use a scoring model $S:\mathcal X\to\mathbb R$ fitted independently of calibration and test observations. Larger $S(X)$ indicates a more promising candidate, but the score does not define the true top-$k$ target. Independent uniform score tie labels yield the lexicographic comparisons $\bar S_i^c=(S(X_i^c),U_i^c)$ and $\bar S_j^t=(S(X_j^t),U_j^t)$.}

\subsection{The \crBH{} procedure}
\label{subsec:projection}

A fundamental challenge in our inductive setting is the size mismatch between the calibration ranking problem (size $n$) and the test ranking problem (size $m$). To motivate the construction, first suppose that the calibration and test pools have the same size, $n=m$. Then the indicator $N_i^c := \mathbbm{1}\{R_i^c>k\}$ directly identifies whether calibration item $i$ lies outside the calibration top-$k$ set. Because the calibration and test ranks share the same scale, this indicator provides the natural calibration analogue of the test-pool null event for top-$k$ selection.

When $n\neq m$, however, the observed calibration rank and the test top-$k$ event live on different rank scales. Consequently, the indicator $\mathbbm{1}\{R_i^c>k\}$ is not the appropriate null calibration label for the size-$m$ test problem. We use two explicitly distinct auxiliary rank constructions. For $n\le m$, place all $n$ calibration ranks in a uniformly chosen size-$n$ subset of $m$ ordered slots, and let $\widetilde R_i$ be the slot of calibration rank $R_i^c$. For $n>m$, merge all $n$ calibration labels with $m-1$ exchangeable competitor labels; $\widetilde R_i$ is the rank of item $i$ among itself and those competitors. The first construction augments the entire calibration pool; the second compares one calibration item with new competitors. Their probability meanings are not interchangeable. {For example, with $n=2,m=4,k=2$, uniformly placing the two ordered calibration items into two of the four rank slots gives six equally likely placements. Rank 1 is outside the top two in one placement and rank 2 in five, giving $(q_1^\star,q_2^\star)=(1/6,5/6)$. The auxiliary competitors in the $n>m$ construction are mathematical markers, not extra observed labels.}

Define the auxiliary projected null indicator
\begin{equation}
\label{eq:projected-null-indicator}
N_i^{\mathrm{proj}}
:=
\mathbbm{1}\{\widetilde R_i>k\}.
\end{equation}
Because $N_i^{\mathrm{proj}}$ is not directly observed given $R_i^c$, we use its conditional expectation:
\begin{equation}
\label{eq:projected-null-probability}
q_i^\star
:=
\mathbb{E}\left[N_i^{\mathrm{proj}}\mid R_i^c\right]
=
\mathbb{P}\left(\widetilde R_i>k\mid R_i^c\right),
\qquad i\in[n].
\end{equation}
The following theorem provides the exact closed-form expressions for $q_i^\star$.

\begin{theorem}[Exact rank-projection probabilities]
\label{thm:exact-weight}
Let $r=R_i^c$ and fix $k\in\{1,\dots,m\}$.
\begin{align*}
q_i^\star&=\sum_{x=\max(0,n-(m-k))}^{\min(r-1,k,n)}
\frac{\binom{k}{x}\binom{m-k}{n-x}}{\binom{m}{n}}, &&n\le m,\\
q_i^\star&=\sum_{x=\max(0,r+k-m)}^{r-1}
\frac{\binom{n}{x}\binom{m-1}{r+k-1-x}}{\binom{n+m-1}{r+k-1}}, &&n>m.
\end{align*}
Writing $\pi=(m-k)/m$, these weights satisfy $\sum_{i=1}^nq_i^\star=n\pi$.
\end{theorem}

Appendix~\ref{subsec:proof-exact-weight} derives both formulas; Appendix~\ref{subsec:exact-step-ablation} compares exact projection with a mass-matched scaled-rank approximation sharing its total mass and equal-size limit. {The exact construction gives finite combinatorial probabilities, but is not the only weighting scheme with the stated first-order asymptotic behavior (Proposition~\ref{prop:rebuttal-step}).}

Thus, in \eqref{eq:p-det}, $q_i^\star$ supplies fractional null-reference weight: higher values contribute more null evidence. It is the conditional expectation of an auxiliary projected-null indicator, not a posterior probability that the calibration item is intrinsically null.

\begin{remark}[Equal-size sanity check]
When $n=m$, projection does not change the rank scale, so $\widetilde R_i=R_i^c$ and $q_i^\star=\mathbbm{1}\{R_i^c>k\}$. Thus, the projected null weights reduce to ordinary binary calibration null labels, and the subsequent projected statistic has the form of a binary-reference rank statistic. This reduction alone does not establish finite-sample validity for the pool-dependent nulls.
\end{remark}

\begin{definition}[projected conformal statistics]
\label{def:p-det}
For each test item $j\in\{1,\dots,m\}$, define
\begin{equation}
\label{eq:p-det}
p_j
:=
\frac{
1+\sum_{i=1}^n q_i^\star\,\mathbbm{1}\!\left\{\bar S_i^c>\bar S_j^t\right\}
}{
1+\sum_{i=1}^n q_i^\star
}.
\end{equation}
\end{definition}

The leading one is the conformal self-count. Here ``conformal'' denotes score comparison with calibration references, weighted for the pool-dependent top-$k$ null; $p_j$ is a projected statistic, not a universally finite-sample-valid $p$-value (Proposition~\ref{prop:raw-counterexample}).

Once the projected statistics are available, we turn to the step-up rule. In ordinary multiple testing, the null proportion $\pi_0=|\mathcal H_0|/m$ is unknown. In the top-$k$ problem, however, it is deterministic: exactly $k$ test items are truly top-$k$, so exactly $m-k$ hypotheses are null and
\[
\pi_0=\frac{m-k}{m}.
\]
This structural information allows us to use the $\pi_0$-corrected BH level
\[
\alpha'=\min\left(1,\frac{\alpha}{\pi_0}\right)
=
\min\left(1,\frac{m}{m-k}\alpha\right),
\]
leading to the \crBH{} procedure in Algorithm~\ref{alg:ep_bh}.

\begin{algorithm}[tbp]

\caption{\crBH{} for top-$k$ selection}
\label{alg:ep_bh}
\begin{algorithmic}[1]
\Require Calibration feature-rank data $\mathcal{D}_{\mathrm{cal}} = \{(X_i^c, R_i^c)\}_{i=1}^n$, Test features $\mathcal{D}_{\mathrm{test}}^X = \{X_j^t\}_{j=1}^m$, scoring model $S(\cdot)$, target FDR $\alpha \in (0,1)$, target rank $k \in \{1,\dots,m\}$.
\If{$k = m$}
    \Return $\widehat{\mathcal{S}} = \{1, \dots, m\}$
\EndIf
\State \textbf{Step 1: Compute exact rank-projection probabilities}
\For{$i = 1, \dots, n$}
    \State Read the observed internal calibration rank $R_i^c$.
    \State Calculate $q_i^\star$ using the corresponding expression in Theorem~\ref{thm:exact-weight}.
\EndFor
\State \textbf{Step 2: Compute projected conformal statistics}
\For{$j = 1, \dots, m$}
    \State Evaluate $p_j = \frac{1+\sum_{i=1}^n q_i^\star\,\mathbbm{1}\{\bar S_i^c>\bar S_j^t\}}{1+\sum_{i=1}^n q_i^\star}$.
\EndFor
\State \textbf{Step 3: Perform the null-proportion-adjusted BH step-up rule}
\State Calculate the adjusted target FDR: $\alpha' = \min\left(1, \frac{m}{m-k} \alpha\right)$.
\State Sort projected statistics in ascending order, breaking equal values by decreasing $\bar S$ order: $p_{(1)} \le p_{(2)} \le \dots \le p_{(m)}$, and define $p_{(0)} := 0$.
\State Find the cutoff index: $\hat{\ell} = \max \left\{ r \in \{0, \dots, m\} : p_{(r)} \le \frac{r}{m} \alpha' \right\}$.
\State \Return the first $\hat\ell$ test items in this order (empty if $\hat\ell=0$).
\end{algorithmic}
\end{algorithm}

The projected statistics are nondecreasing along the common decreasing score order, so Algorithm~\ref{alg:ep_bh} returns a score prefix. A passing prefix cannot stop inside a block of equal statistics: the remaining equal values pass the larger critical value as well. The prefix formulation therefore agrees with the corresponding BH-style rejection set, while explicitly treating empty output. For $\alpha<\pi$ the unnormalized step-up condition is exactly
\begin{equation}\label{eq:raw-critical}
1+\sum_iq_i^\star\1\{\bar S_i^c>s_{(r)}\}
\le \alpha\left(n+\frac1\pi\right)\frac rm.
\end{equation}
For $\alpha\ge\pi$, $\alpha'=1$ and all projected statistics satisfy $p_j\le1$, so all items are selected.

A visualization of the projected-statistic separation and selection cutoff appears in Appendix~\ref{sec:crbh-supplement}.

\subsection{Asymptotic characterization of \crBH}
\label{subsec:asymptotic}
Condition on independently trained, fixed scoring information. In this asymptotic analysis, calibration and test observations are iid from a fixed population, $n,m\to\infty$, $\tau_m=k/m\to\tau\in(0,1)$, and $0<\alpha<1-\tau$. The ratio $n/m$ need not approach a finite positive limit.

Define randomized population upper-tail quantiles using the independent tie labels of Section~\ref{sec:problem-setup}:
\begin{align*}
W_Y&=1-F_Y(Y^-)-V^Y\{F_Y(Y)-F_Y(Y^-)\},\\
U_S&=1-F_S(S^-)-U^S\{F_S(S)-F_S(S^-)\}.
\end{align*}
The uniform marginals may be dependent; smaller values indicate larger augmented outcomes or scores. Even with outcome ties, population top-$\tau$ membership is $W_Y<\tau$. We use the following tail functions:
\[
N_\tau(z)=\Pbb(U_S\le z,W_Y\ge\tau),\qquad
A_\tau(z)=z-N_\tau(z),\qquad 0\le z\le1.
\]
These nondecreasing functions are 1-Lipschitz. Let
\begin{align*}
z_<&=\sup\bigl(\{z\in[0,1]:N_\tau(z)<\alpha z\}\cup\{0\}\bigr),\\
z_\le&=\sup\{z\in[0,1]:N_\tau(z)\le\alpha z\}.
\end{align*}
\begin{theorem}[Asymptotic FDR and power of crBH]\label{thm:asymptotic}
Under the preceding iid regime, let $R$ be the count returned by Algorithm~\ref{alg:ep_bh}, and let $P_m=TP/k$ be its realized power. For every $\eta>0$,
\begin{align*}
\Pbb(R/m<z_<-\eta)&\to0,&\Pbb(R/m>z_\le+\eta)&\to0,\\
\Pbb(P_m<A_\tau(z_<)/\tau-\eta)&\to0,&
\Pbb(P_m>A_\tau(z_\le)/\tau+\eta)&\to0.
\end{align*}
Consequently,
\[
\frac{A_\tau(z_<)}\tau\le\liminf\Power
\le\limsup\Power\le\frac{A_\tau(z_\le)}\tau.
\]
If $z_<=z_\le=:z^*>0$, then
\[
\frac Rm\xrightarrow{P}z^*,\qquad P_m\xrightarrow{P}\frac{A_\tau(z^*)}{\tau},\qquad
\Power\to\frac{A_\tau(z^*)}{\tau},\qquad \FDR\to\alpha.
\]
\end{theorem}
For intuition, the stable positive boundary $z_<=z_\le=z^*>0$ holds if $g(z)=N_\tau(z)-\alpha z$ has a unique positive sign-changing crossing, with $g<0$ on $(0,z^*)$ and $g>0$ on $(z^*,1]$. Theorem~\ref{thm:asymptotic} bounds asymptotic rejection proportion and power without requiring a finite positive limit of $n/m$. Appendix~\ref{app:asymptotic} proves the result using uniform score-tail approximation at the adaptive cutoff. The single count/power/FDR limit needs boundary agreement; neither finite-sample FDR control nor a zero-boundary limit follows. The regime excludes fixed small $k$ and changing trained scores.
{A useful sufficient condition for a stable positive boundary is that the local null probability $\nu(u)=\mathbb P(W_Y\ge\tau\mid U_S=u)$ has a nondecreasing version and is strictly below $\alpha$ in an initial high-score interval, while $1-\tau>\alpha$. Then the running average $N_\tau(z)/z$ crosses $\alpha$ uniquely at a positive $z$ (Proposition~\ref{prop:rebuttal-crossing}).}

\begin{corollary}[Oracle ordering for asymptotic selection]\label{cor:optimal-score}
Consider population rules $d:\mathcal X\to[0,1]$ with deterministic limiting selection masses and constraint
$\Ebb[(1-\eta_\tau(X)-\alpha)d(X)]\le0$, where
$\eta_\tau(x)=\Pbb(W_Y<\tau\mid X=x)$.
An oracle power-maximizing rule is an upper level set of $\eta_\tau$, with possible randomization on its boundary. A score preserving this ordering and satisfying the stable positive boundary conditions of Theorem~\ref{thm:asymptotic} attains the oracle asymptotic power within this population rule class.
\end{corollary}
Appendix~\ref{app:oracle} proves this result for the stated rule class, without asserting uniqueness or optimality over unrestricted batch-level randomization in general.

\subsection{How the ranking model affects FDR and power}
\label{subsec:model-effect}

For \crBH{}, the asymptotic conclusions require the boundary conditions of Theorem~\ref{thm:asymptotic}. The ranking model mainly affects power in this regime. At a fixed operating level, the relevant criterion is whether the score-induced selected region approximates the corresponding oracle upper level set of
\[
\eta_\tau(x)=\Pbb(W_Y<\tau\mid X=x),
\]
especially near the top-$k$ boundary. If high power is desired across operating levels, the score must preserve the ordering induced by $\eta_\tau$ more broadly. Distortions near the relevant top-tail boundary can assign systematically low scores to true top-$k$ items and high scores to null items, making the projected statistics more conservative and reducing power.

Thus, the relevant notion of model quality is not global prediction accuracy but recovery of the oracle selected region at the operating cutoff, together with broader preservation of the top-tail ordering when performance across cutoffs matters. Appendix~\ref{sec:appendix-model-choice} studies this model-dependence in detail, and Subsection~\ref{subsec:model-matching-appendix} gives the theoretical model-class matching analysis, while the accompanying controlled experiment validates the same effect empirically.

\subsection{Optional finite-sample certification}\label{sec:certification}
\textbf{Raw \crBH{} does not admit universal finite-sample FDR control.} The asymptotic qualification in Theorem~\ref{thm:asymptotic} is essential rather than merely technical: Appendix~\ref{app:counterexample} gives an explicit jointly exchangeable continuous-outcome counterexample for which finite-sample FDR exceeds the nominal level. For settings requiring an exact finite-sample guarantee, we therefore provide an optional conservative certification layer under exchangeability. With prespecified $\delta,\gamma>0$ and $\delta+\gamma<\alpha$, it hardens part of the fractional reference mass using lower-rank calibration items, constructs a certified score prefix, and returns a prefix contained in the raw \crBH{} proposal. The full risk split and detailed construction of this optional finite-sample certification procedure appear in Appendix~\ref{app:cert-details}.

\newcounter{rawCounterexampleNumber}
\stepcounter{theorem}
\setcounter{rawCounterexampleNumber}{\value{theorem}}

\begin{theorem}[Finite-sample FDR control of Certified-crBH]\label{thm:cert-finite}
Under Assumption~\ref{ass:exchangeability}, with the prespecified budgets and tie handling above, Algorithm~\ref{alg:certified} satisfies $\FDR\le\alpha$ for every finite $n,m\ge1$ and $1\le k\le m$. In the nontrivial branch, pathwise,
\[
\widehat S_{\rm core}\subseteq\widehat S_{\rm cert}\subseteq\widehat S_{\rm crBH},\qquad
\FDP_{\rm cert}\le\FDP_{\rm core}+\gamma,
\]
and $\FDR_{\rm core}\le\lambda+\epsilon_h(r_0)\le\alpha-\gamma$.
\end{theorem}
The proof is in Appendices~\ref{app:finite-proofs} and~\ref{app:cert-proof}. Under a stable positive asymptotic boundary, the certification layer is first-order free (Corollary~\ref{cor:cert-free} in Appendix~\ref{app:cert-details}). The main empirical analysis focuses on \crBH{}; supplementary paired experiments quantify the conservativeness of this optional safeguard.

\paragraph{How certification spends the error budget.}
Consider the case $\alpha<\pi$ in which selecting every item would exceed the target. Set $\lambda=\alpha-\delta-\gamma$. The core uses $\lambda$ for its step-up rule and reserves $\delta$ for uncertainty about the calibration rank cutoff. Specifically, calibration items ranked below the top $h$ receive unit null weight, while the top $h$ retain their projected weights. Increasing $h$ lets more items keep fractional weights, but also increases the risk that the calibration cutoff admits too many test items. Equation~\eqref{ra:eq:epsilon} bounds this risk by the expected excess beyond $k$, scaled by the smallest possible nonempty core size and capped at one before averaging. We choose the largest $h$ that keeps this bound within $\delta$.

The remaining budget $\gamma$ limits how far the certified list can extend beyond the core. If the core contains $r>0$ items and the expanded prefix contains $R$ items, even if every added item is a false discovery,
\[
 \FDP_{\rm cert}\le \frac{r}{R}\FDP_{\rm core}+\frac{R-r}{R}
 \le \FDP_{\rm core}+\gamma
 \qquad\text{whenever}\quad R\le r/(1-\gamma).
\]
For instance, with $\gamma=0.005$, a core of 199 items permits one more selection if the raw list contains at least 200 items. A core of 198 permits none. An empty core always yields an empty certified list. This integer constraint helps explain why expansion recovers little power on short lists.
\section{Experiments}
\label{sec:experiments}

\subsection{Experimental setup}
\label{subsec:experimental-setup}

We evaluate RankNet, LambdaMART, and RankSVM on Synthetic, ESOL, Yummly28K, and MIMIC-IV (Appendix~\ref{subsec:appendix-datasets}). FDR is mean per-run FDP, power is mean true top-$k$ recovery, and \#Sel. is mean selection count. At $\alpha=0.1$, the main benchmark uses 1,000 repetitions; sweeps use 300 with $\pm1.96$ MCSE, conditional on fixed application models and datasets (Appendix~\ref{subsec:appendix-repro}). Further studies vary ranking quality, $n/m$, $k/m$, $\alpha$, model class, and rank projection.

In each repetition, the target is the realized top-$k$ set in the test pool, defined from outcomes unavailable to the selector; selection instead uses the fitted ranking scores and calibration data. Power therefore measures recovery of that target, not agreement with the model's own top-$k$ list. ESOL ranks measured solubility, Yummly28K uses its fixed hidden-anchor ingredient-distance target, and MIMIC-IV ranks remaining ICU stay after the first 24 hours (Appendix~\ref{subsec:appendix-datasets}). MCSEs quantify repeated calibration/test resampling, not model-training or new-dataset uncertainty.

\subsection{Finite-sample empirical performance of \crBH}
\label{subsec:experimental-results}

\textbf{High-yield settings show near-nominal empirical FDR.} Table~\ref{tab:main-validation} gives FDR/power $0.0970/0.9339$ for Synthetic/RankNet, $0.0974/0.9586$ for Synthetic/RankSVM, and $0.0962/0.8207$ for Yummly28K/RankSVM. MIMIC-IV/RankNet gives $0.100063/0.2855$; its FDR exceeds $0.1$ by only $0.000063$ ($0.22$ MCSE), indistinguishable at this Monte Carlo resolution.

\textbf{Low discovery yield accompanies conservative empirical FDR.} ESOL/RankSVM selects $0.2$ items on average, with power $0.0012$ and FDR $0.0034$; FDR must therefore be read alongside yield.

\textbf{Better ranking quality primarily raises power.} Reducing Synthetic noise from $0.9$ to $0.35$ raises power $0.247\to0.823$ while empirical FDR moves only $0.090\to0.097$ (Appendix~\ref{fig:synthetic-sweeps}). \textbf{Model-class matching changes top-tail power.} Linear-sparse signals favor RankSVM ($0.728$), threshold interactions LambdaMART ($0.537$), and hidden-anchor signals RankNet ($0.277$). This change in the leading model reflects score geometry near the operating cutoff (Section~\ref{sec:appendix-model-choice}; Appendix~\ref{subsec:model-choice-experiment}).

\textbf{Small calibration budgets make selection more conservative.} For Synthetic/RankSVM, $n/m:0.05\to1$ raises power $0.862\to0.962$ and empirical FDR $0.060\to0.099$. \mbox{\textbf{Larger $k/m$ improves recovery.}} At $k/m=0.05/0.5$, power is $0.563/0.958$ and empirical FDR $0.087/0.099$; Appendix~\ref{fig:synthetic-sweeps} gives both full curves and their MCSEs.

\begin{table}[!t]
\caption{\textbf{Uncalibrated model top-$k$ versus \crBH{} on the same main-benchmark trials.} At $\alpha=0.1$, each configuration uses 1,000 paired repetitions. Model top-$k$ always selects exactly $k$ items per trial; its power equals model precision@$k$ and its FDP equals one minus that quantity. It has no FDR guarantee. \crBH{} is the FDR-aware selective procedure; \#Sel. is its mean selection count. Yummly28K uses the artificial hidden-anchor target.}
\label{tab:main-validation}
\centering
\small
\setlength{\tabcolsep}{4pt}
\begin{tabular}{@{}llrrrrr@{}}
\toprule
 & & \multicolumn{2}{c}{Model top-$k$} & \multicolumn{3}{c}{\crBH{} (ours)} \\
\cmidrule(lr){3-4}\cmidrule(l){5-7}
Dataset & Model & FDR & Power & FDR & Power & \#Sel. \\
\midrule
Synthetic & RankNet & 0.0790 & 0.9210 & 0.0970 & 0.9339 & 518.3 \\
 & LambdaMART & 0.2185 & 0.7815 & 0.0938 & 0.4721 & 263.3 \\
 & RankSVM & 0.0642 & 0.9358 & 0.0974 & 0.9586 & 532.3 \\
\midrule
ESOL & RankNet & 0.3165 & 0.6835 & 0.0442 & 0.0490 & 6.4 \\
 & LambdaMART & 0.4303 & 0.5697 & 0.0645 & 0.0873 & 10.4 \\
 & RankSVM & 0.4612 & 0.5389 & 0.0034 & 0.0012 & 0.2 \\
\midrule
Yummly28K & RankNet & 0.2592 & 0.7408 & 0.0875 & 0.3982 & 45.4 \\
 & LambdaMART & 0.3480 & 0.6520 & 0.0706 & 0.2173 & 25.3 \\
 & RankSVM & 0.1152 & 0.8848 & 0.0962 & 0.8207 & 92.6 \\
\midrule
MIMIC-IV & RankNet & 0.2721 & 0.7279 & 0.1001 & 0.2855 & 2375.6 \\
 & LambdaMART & 0.3151 & 0.6849 & 0.0994 & 0.0521 & 435.9 \\
 & RankSVM & 0.2760 & 0.7240 & 0.0994 & 0.2189 & 1821.3 \\
\bottomrule
\end{tabular}
\end{table}

\begin{figure}[!tbp]
    \centering
    \includegraphics[width=\linewidth]{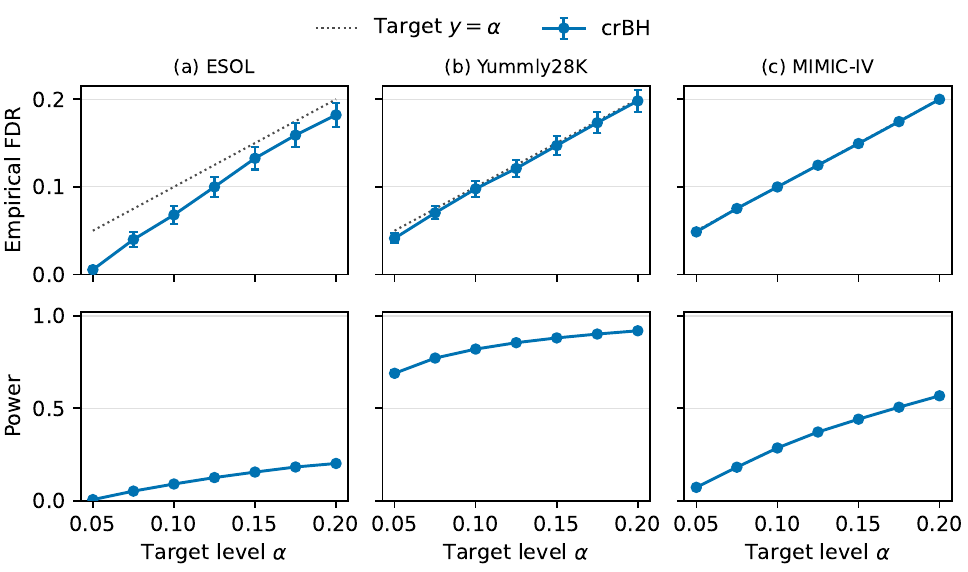}
    \caption{\textbf{Empirical FDR and power of \crBH{} across nominal levels.} Columns show ESOL/LambdaMART, Yummly28K/RankSVM, and MIMIC-IV/RankNet; the top row plots mean per-run FDP against $\alpha$, and the bottom row plots power. Each point uses 300 Monte Carlo repetitions with $\pm1.96$ MCSE error bars. The dotted diagonal $y=\alpha$ is the nominal FDR reference. Yummly28K uses the artificial hidden-anchor target.}
    \label{fig:realdata-alpha-sweep}
\end{figure}

\textbf{Nominal level trades reliability for discovery yield.} At $\alpha=0.20$, Yummly28K/MIMIC-IV give empirical FDR $0.198/0.200$ and power $0.920/0.568$; their FDR curves follow the nominal level, whereas low-yield ESOL remains conservative (Figure~\ref{fig:realdata-alpha-sweep}).

\textbf{Exact projection matters most when rank scales differ.} The mass-matched step shares the BH rule and reference mass, isolating projection shape. At $n/m=0.05$, exact/step FDR is $0.0605/0.0782$ and power $0.8619/0.8958$; at $n=m$ both coincide. Secondary paired Yummly28K/RankSVM trials give $0.0978/0.1034$ FDR and $0.8205/0.8326$ power. Exact is more conservative here, at a power cost rather than universal dominance (Appendix~\ref{subsec:exact-step-ablation}, Figure~\ref{fig:exact-step-projection}).

\subsection{Comparison with uncalibrated model top-$k$}
\label{subsec:model-topk-comparison}

\textbf{Uncalibrated model top-$k$ often exceeds target FDR.} It returns $k$ without calibration, so power equals precision@$k$ and FDP its complement. On the same 1,000 trial pairs, 10/12 empirical FDRs exceed $0.1$ ($0.1152$--$0.4612$). The two exceptions are strong Synthetic/RankNet and RankSVM \mbox{rankings}, with FDR $0.0790$ and $0.0642$ (Figure~\ref{fig:model-topk-vs-crbh}(a)).

{The model top-$k$ comparison is visualized in Appendix~\ref{fig:model-topk-vs-crbh}.}

\textbf{FDR calibration has a model-dependent power cost.} Negative $\Delta\mathrm{Power}$ versus unconstrained top-$k$ does not invalidate the FDR-aware objective: \crBH{} often shortens the prefix where model-only FDR is high, but selects more than $k$ with positive power differences in two strong Synthetic settings (Figure~\ref{fig:model-topk-vs-crbh}(b)). \textbf{Exact finite-sample certification can be conservative.} The optional safeguard lowers FDR but often reduces power under its assumptions (Appendix~\ref{subsec:cert-empirical-supplement}).

\subsection{Learn-then-Test comparisons and patient-disjoint evaluation}
\label{subsec:new-rebuttal-experiments}
\begingroup
We compare with Learn-then-Test (LTT), which calibrates a threshold using multiple fully ranked historical lists \citep{angelopoulos2023recs}, whereas \crBH{} uses ranks in a single calibration pool. The calibrated methods use a shared frozen scorer and paired test pools; their calibration data interfaces and guarantee forms differ.
\begin{table}[t]
\centering\small\setlength{\tabcolsep}{5pt}
\caption{\textbf{Paired comparisons.} Empirical FDR / power at the stated $\alpha$. The baseline is LTT for Synthetic/Yahoo and uncalibrated model top-$k$ for MIMIC. Protocols and full uncertainty are in Appendix~\ref{app:new-evidence}.}
\label{tab:rebuttal-main}
\begin{tabular}{lcccc}
\toprule
Setting & $\alpha$ & Raw \crBH{} & Certified & Baseline \\
\midrule
Synthetic, $\sigma=.20$ & .10 & .0849 / .5590 & .0143 / .2810 & .0384 / .4380 \\
Yahoo Set 1 & .30 & .1211 / .1155 & .0434 / .0370 & .2788 / .1849 \\
MIMIC-IV, 24h & .10 & .0999 / .3303 & .0832 / .2650 & .2681 / .7319 \\
\bottomrule
\end{tabular}
\end{table}
Table~\ref{tab:rebuttal-main} shows that raw \crBH{} recovers more qualifying items than LTT on large synthetic pools, with higher empirical FDR. On short Yahoo lists ($m=5$--65), LTT recovers more items and \crBH{} often abstains. In the 54,551-patient MIMIC-IV study, selecting the model's top-$k$ yields the highest power but exceeds the FDR target. Appendix~\ref{app:new-evidence} examines the effect of scorer quality on measured CARA activities and the effect of small $k$ on abstention.
\endgroup

\paragraph{What changes when calibration labels are scarce?}
In the synthetic experiment, both methods use the same number $B$ of calibration labels. LTT groups them into $B/100$ ranked lists of length 100, whereas \crBH{} uses a single ranking of all $B$ items. At noise level $0.20$, LTT makes no discoveries with 50 lists. Its power increases to $0.438$ with 500 lists, overtaking Certified-\crBH{} ($0.281$). Raw \crBH{} achieves power $0.559$ at that budget. Across 300 paired trials, its power advantage over LTT is $0.121$ (95\% Monte Carlo interval $[0.098,0.144]$), accompanied by higher empirical FDR ($0.085$ versus $0.038$). These results compare two uses of a fixed label budget under different error guarantees.

\paragraph{How often does a query receive an answer?}
On Yahoo, LTT uses historical queries, while \crBH{} uses labeled items from the current query. At $\alpha=0.30$, LTT returns a nonempty list for $56.9\%$ of query evaluations, compared with $17.3\%$ for raw \crBH{} and $6.3\%$ for Certified-\crBH{}. Since an empty list contributes zero to the FDP, the marginal error decomposes as
\[
 \FDR=\Pbb(R>0)\,\Ebb[\FDP\mid R>0] \qquad \text{if }\Pbb(R>0)>0.
\]
For raw \crBH{}, the empirical FDR of $0.121$ thus corresponds to a mean FDP of about $0.701$ among nonempty lists. The distinction matters to a user who sees only returned lists. On the main split, the minimum nonempty size exceeds $k$ for 3,711 of 5,045 queries. Even perfect ordering would then place at least one false discovery in any nonempty output on those queries.

\paragraph{What does certification cost in a large pool?}
In the patient-disjoint MIMIC-IV experiment, both procedures return a nonempty list in all 1,000 trials. With $k=5{,}455$ and $\alpha=0.10$, certification reduces the mean number selected from $2{,}003.3$ to $1{,}578.1$. Of the $425.2$ items removed on average, $356.4$ are true positives and $68.8$ are false discoveries. The 95\% Monte Carlo interval for raw FDR, $[0.0993,0.1005]$, includes the target. This interval quantifies resampling uncertainty for a fixed scorer and cohort. It does not account for refitting or transfer to another hospital.

\section{Limitations}
The guarantee for raw \crBH{} is asymptotic (Proposition~\ref{prop:raw-counterexample} gives a finite-sample counterexample). Certification requires joint exchangeability of calibration and test items. Distribution shift or temporal dependence can violate this assumption. Both methods require reliable calibration ranks and target the randomized ordering in Section~\ref{sec:problem-setup} when outcomes tie. For small $k$ or short lists, the minimum size of a nonempty selection can force frequent abstention.

\section{Conclusion}
Rank projection lets us use a single ranked calibration pool to screen a test pool of a different size. The choice between raw and certified \crBH{} depends on whether finite-sample control is essential. In the patient-disjoint MIMIC-IV experiment at $\alpha=0.10$, certification reduced empirical FDR from $0.100$ to $0.083$ and power from $0.330$ to $0.265$. On short Yahoo lists, Learn-then-Test recovered more relevant items when multiple ranked calibration lists were available.

\label{paper:mainend}

\subsection*{Reproducibility statement}
The \href{https://anonymous.4open.science/r/TopKRankReview27A6/}{review archive} contains the rank projection utilities, both selection rules, and the patient-disjoint MIMIC-IV evaluation workflow. Appendix~\ref{app:new-evidence} describes the LTT comparisons, Yahoo and CARA experiments, and sparse-$k$ stress tests. The archive does not include restricted patient records or licensed Yahoo data.

\subsection*{Ethics statement}
The patient-disjoint MIMIC-IV experiment evaluates retrospective ranking performance. We report aggregate results and keep patients disjoint across training, calibration, and testing in this evaluation. A bound on the expected proportion of false discoveries does not guarantee that an individual selection is correct or that a clinical intervention would benefit a patient.

\subsection*{AI use statement}
Generative AI tools were used to assist with manuscript polishing and editing, to check mathematical derivations and proof steps, and to help write and debug experimental code. All AI-assisted theoretical arguments, code, and manuscript changes were reviewed and verified by the authors. The authors made the final research decisions and take full responsibility for all claims, proofs, experiments, code, and text in this work.

\subsubsection*{Acknowledgments}
This work was supported by the National Key R\&D Program of China (No.~2025YFA1018600) and the Guangdong Basic and Applied Basic Research Foundation (Grant No.~2026A1515011367).
This project is also supported by the Jiangsu Provincial Key Discipline Construction Project (Statistics) and the open project of the Joint Lab for Statistics and Finance (Grant No.~2025JLSF101).
We thank Shenzhen Guangming Science City Development and Construction Co., Ltd. and its Material Genome Big-Science Facilities Platform for providing technical support and assistance in data collection and analysis.

\bibliography{main}

@article{hunkenschroer2022ai,
  author = {Anna Lena Hunkenschroer and Christoph Luetge},
  title = {Ethics of {AI}-Enabled Recruiting and Selection: A Review and Research Agenda},
  journal = {Journal of Business Ethics},
  year = {2022},
  volume = {178},
  pages = {977--1007}
}

@inproceedings{yang2012top, series={{RecSys} 2012}, title={On top-k recommendation using social networks}, url={http://dx.doi.org/10.1145/2365952.2365969}, DOI={10.1145/2365952.2365969}, booktitle={Proceedings of the sixth {ACM} conference on Recommender systems}, publisher={ACM}, author={Yang, Xiwang and Steck, Harald and Guo, Yang and Liu, Yong}, year={2012}, month={September}, pages={67--74}, collection={{RecSys} 2012} }

@article{liu2009learning,
  author = {Tie{-}Yan Liu},
  title = {Learning to Rank for Information Retrieval},
  journal = {Foundations and Trends in Information Retrieval},
  year = {2009},
  volume = {3},
  number = {3},
  pages = {225--331}
}

@article{delaney2004esol,
  author = {John S. Delaney},
  title = {{ESOL}: Estimating Aqueous Solubility Directly from Molecular Structure},
  journal = {Journal of Chemical Information and Computer Sciences},
  year = {2004},
  volume = {44},
  number = {3},
  pages = {1000--1005}
}

@article{johnson2023mimiciv,
  author = {Alistair E. W. Johnson and Lucas Bulgarelli and Lu Shen and Alvin Gayles and Ayad Shammout and Steven Horng and Tom J. Pollard and Sicheng Hao and Benjamin Moody and Brian Gow and Li{-}Wei H. Lehman and Leo A. Celi and Roger G. Mark},
  title = {{MIMIC-IV}, a freely accessible electronic health record dataset},
  journal = {Scientific Data},
  year = {2023},
  volume = {10},
  number = {1},
  pages = {1}
}

@article{harutyunyan2019multitask,
  author = {Hrayr Harutyunyan and Hrant Khachatrian and David C. Kale and Greg Ver Steeg and Aram Galstyan},
  title = {Multitask learning and benchmarking with clinical time series data},
  journal = {Scientific Data},
  year = {2019},
  volume = {6},
  number = {1},
  pages = {96}
}

@inproceedings{gupta2022mimicivpipeline,
  author = {Mehak Gupta and Brennan Gallamoza and Nicolas Cutrona and Pranjal Dhakal and Raphael Poulain and Rahmatollah Beheshti},
  title = {An Extensive Data Processing Pipeline for {MIMIC-IV}},
  booktitle = {Proceedings of the 2nd Machine Learning for Health Symposium},
  series = {Proceedings of Machine Learning Research},
  volume = {193},
  pages = {311--325},
  year = {2022}
}

@misc{yummly28k_readme,
  author = {{Yummly28K Dataset Release}},
  title = {Yummly28K dataset readme},
  year = {2017},
  howpublished = {Bundled dataset documentation included with the local Yummly28K release used in this work},
  note = {The readme attributes the dataset to Weiqing Min, Shuqiang Jiang, Jitao Sang, Huayang Wang, Xinda Liu, and Luis Herranz, ``Being a Super Cook: Joint Food Attributes and Multi-Modal Content Modeling for Recipe Retrieval and Exploration,'' {IEEE} Transactions on Multimedia, 2017}
}

@inproceedings{burges2005ranknet,
  author = {Christopher J. C. Burges and Tal Shaked and Erin Renshaw and Ari Lazier and Matt Deeds and Nicole Hamilton and Greg Hullender},
  title = {Learning to Rank using Gradient Descent},
  booktitle = {Proceedings of the 22nd International Conference on Machine Learning},
  year = {2005},
  pages = {89--96},
  publisher = {ACM}
}

@techreport{burges2010lambdamart,
  author = {Christopher J. C. Burges},
  title = {From {RankNet} to {LambdaRank} to {LambdaMART}: An Overview},
  institution = {Microsoft Research},
  year = {2010},
  number = {{MSR-TR-2010-82}}
}

@inproceedings{joachims2002optimizing,
  author = {Thorsten Joachims},
  title = {Optimizing Search Engines Using Clickthrough Data},
  booktitle = {Proceedings of the 8th {ACM} {SIGKDD} International Conference on Knowledge Discovery and Data Mining},
  year = {2002},
  pages = {133--142},
  publisher = {ACM}
}

@article{angelopoulos2023gentle,
  author = {Anastasios N. Angelopoulos and Stephen Bates},
  title = {Conformal Prediction: A Gentle Introduction},
  journal = {Foundations and Trends in Machine Learning},
  year = {2023},
  volume = {16},
  number = {4},
  pages = {494--591}
}

@article{jin2023selection,
  author = {Ying Jin and Emmanuel J. Cand{\`e}s},
  title = {Selection by Prediction with Conformal p-values},
  journal = {Journal of Machine Learning Research},
  year = {2023},
  volume = {24},
  number = {244},
  pages = {1--41}
}

@article{bates2023outliers,
  author = {Stephen Bates and Emmanuel Cand{\`e}s and Lihua Lei and Yaniv Romano and Matteo Sesia},
  title = {Testing for Outliers with Conformal p-values},
  journal = {The Annals of Statistics},
  year = {2023},
  volume = {51},
  number = {1},
  pages = {149--178}
}

@book{feller1968probability,
  author = {William Feller},
  title = {An Introduction to Probability Theory and Its Applications, Volume 1},
  edition = {3},
  publisher = {John Wiley \& Sons},
  year = {1968},
  isbn = {9780471257080}
}

@inproceedings{fermanian2025transductive,
  author    = {Jean-Baptiste Fermanian and Pierre Humbert and Gilles Blanchard},
  title     = {Transductive Conformal Inference for Full Ranking},
  booktitle = {Advances in Neural Information Processing Systems},
  volume = {38},
  doi = {10.52202/085713-0212},
  url = {https://arxiv.org/abs/2501.11384v3},
  year      = {2025}
}

@article{liao2026distribution,
  author = {Wenbo Liao and Huipeng Huang and Chen Jia and Huajun Xi and Hao Zeng and Hongxin Wei},
  title = {Distribution-informed Efficient Conformal Prediction for Full Ranking},
  journal = {arXiv preprint arXiv:2601.23128},
  year = {2026}
}

@book{vovk2005algorithmic,
  title     = {Algorithmic Learning in a Random World},
  author    = {Vovk, Vladimir and Gammerman, Alexander and Shafer, Glenn},
  year      = {2005},
  publisher = {Springer}
}

@article{shafer2008tutorial,
  title   = {A Tutorial on Conformal Prediction},
  author  = {Shafer, Glenn and Vovk, Vladimir},
  journal = {Journal of Machine Learning Research},
  volume  = {9},
  pages   = {371--421},
  year    = {2008}
}

@article{lei2018distribution,
  title     = {Distribution-Free Predictive Inference for Regression},
  author    = {Lei, Jing and {G'Sell}, Max and Rinaldo, Alessandro and Tibshirani, Ryan J. and Wasserman, Larry},
  journal   = {Journal of the American Statistical Association},
  volume    = {113},
  number    = {523},
  pages     = {1094--1111},
  year      = {2018},
  publisher = {Taylor \& Francis},
  doi       = {10.1080/01621459.2017.1307116}
}

@inproceedings{romano2019conformalized,
  title     = {Conformalized Quantile Regression},
  author    = {Romano, Yaniv and Patterson, Evan and Cand{\`e}s, Emmanuel J.},
  booktitle = {Advances in Neural Information Processing Systems},
  volume    = {32},
  year      = {2019}
}

@inproceedings{romano2020classification,
  title     = {Classification with Valid and Adaptive Coverage},
  author    = {Romano, Yaniv and Sesia, Matteo and Cand{\`e}s, Emmanuel J.},
  booktitle = {Advances in Neural Information Processing Systems},
  volume    = {33},
  year      = {2020}
}

@article{bates2021distribution,
  title   = {Distribution-Free, Risk-Controlling Prediction Sets},
  author  = {Bates, Stephen and Angelopoulos, Anastasios N. and Lei, Lihua and Malik, Jitendra and Jordan, Michael I.},
  journal = {Journal of the ACM},
  volume  = {68},
  number  = {6},
  year    = {2021},
  doi     = {10.1145/3478535}
}

@article{angelopoulos2025learn,
  title   = {Learn Then Test: Calibrating Predictive Algorithms to Achieve Risk Control},
  author  = {Angelopoulos, Anastasios N. and Bates, Stephen and Cand{\`e}s, Emmanuel J. and Jordan, Michael I. and Lei, Lihua},
  journal = {The Annals of Applied Statistics},
  volume  = {19},
  number  = {2},
  pages   = {1641--1662},
  year    = {2025},
  doi     = {10.1214/24-AOAS1998}
}

@article{marandon2024conformal,
  title   = {Conformal Link Prediction for False Discovery Rate Control},
  author  = {Marandon, Ariane},
  journal = {TEST},
  volume = {33},
  number = {4},
  pages = {1062--1083},
  year    = {2024},
  doi     = {10.1007/s11749-024-00934-w}
}

@inproceedings{cao2007learning,
  title={Learning to rank: from pairwise approach to listwise approach},
  author={Cao, Zhe and Qin, Tao and Liu, Tie-Yan and Tsai, Ming-Feng and Li, Hang},
  booktitle={Proceedings of the 24th international conference on Machine learning},
  pages={129--136},
  year={2007}
}

@book{manning2008introduction,
  author    = {Christopher D. Manning and Prabhakar Raghavan and Hinrich Sch{\"u}tze},
  title     = {Introduction to Information Retrieval},
  publisher = {Cambridge University Press},
  year      = {2008}
}

@book{baeza2011modern,
  author    = {Ricardo Baeza-Yates and Berthier Ribeiro-Neto},
  title     = {Modern Information Retrieval: The Concepts and Technology behind Search},
  publisher = {Addison-Wesley Professional},
  edition   = {2nd},
  year      = {2011}
}

@book{ricci2015handbook,
  editor    = {Francesco Ricci and Lior Rokach and Bracha Shapira},
  title     = {Recommender Systems Handbook},
  publisher = {Springer},
  edition   = {2nd},
  year      = {2015}
}

@book{jannach2010recommender,
  author    = {Dietmar Jannach and Markus Zanker and Alexander Felfernig and Gerhard Friedrich},
  title     = {Recommender Systems: An Introduction},
  publisher = {Cambridge University Press},
  year      = {2010}
}

@article{brin1998anatomy,
  author    = {Sergey Brin and Lawrence Page},
  title     = {The Anatomy of a Large-Scale Hypertextual Web Search Engine},
  journal   = {Computer Networks and ISDN Systems},
  volume    = {30},
  number    = {1-7},
  pages     = {107--117},
  year      = {1998}
}

@book{croft2009search,
  author    = {W. Bruce Croft and Donald Metzler and Trevor Strohman},
  title     = {Search Engines: Information Retrieval in Practice},
  publisher = {Addison-Wesley Professional},
  year      = {2009}
}

@inproceedings{angelopoulos2023recs,
  title={Recommendation Systems with Distribution-Free Reliability Guarantees},
  author={Angelopoulos, Anastasios N. and Krauth, Karl and Bates, Stephen and Wang, Yixin and Jordan, Michael I.},
  booktitle={Proceedings of the Twelfth Symposium on Conformal and Probabilistic Prediction with Applications},
  series={Proceedings of Machine Learning Research},
  volume={204},
  pages={175--193},
  year={2023},
  publisher={PMLR},
  url={https://proceedings.mlr.press/v204/angelopoulos23a.html}
}

@inproceedings{wang2024after,
  title={Conformalized Multiple Testing after Data-dependent Selection},
  author={Wang, Xiaoning and Huo, Yuyang and Peng, Liuhua and Zou, Changliang},
  booktitle={Advances in Neural Information Processing Systems},
  volume={37},
  year={2024},
  doi={10.52202/079017-1867}
}

@article{liu2022btlinference,
  title={Lagrangian Inference for Ranking Problems},
  author={Liu, Yue and Fang, Ethan X. and Lu, Junwei},
  journal={Operations Research},
  volume={71},
  number={1},
  pages={202--223},
  year={2023},
  doi={10.1287/opre.2022.2313}
}
\clearpage
\appendix
\section{Datasets used in the experiments}
\label{subsec:appendix-datasets}

\paragraph{Synthetic.}
The synthetic benchmark is generated in-house. It is used in two roles: the main validation table, where we evaluate standard selective top-$k$ performance under controlled exchangeable sampling, and the targeted synthetic studies, where we vary either the noise level or the geometry of the top-tail signal. This lets us isolate how score quality and model-class matching affect power without changing the crBH selection procedure. The main synthetic benchmark uses noise scale $0.2$.

\paragraph{ESOL.}
ESOL \citep{delaney2004esol} is a small molecular-solubility benchmark with continuous labels. We treat it as a ranking problem by using the observed solubility values to define the test-pool top-$k$ set. In the experiments, ESOL serves as a compact real-data benchmark where modest changes in ranking quality produce visible changes in selective power. The main ESOL experiment uses Morgan-only features and a 564/225/339 training/calibration/test split.

\paragraph{Yummly28K.}
Yummly28K provides real recipe covariates from the dataset release documented by \citet{yummly28k_readme}. In our experiment, the ranking target is semi-synthetic: a fixed hidden recipe/ingredient anchor defines an artificial ingredient-distance response. The experiment therefore evaluates top-$k$ selection for this constructed target rather than measured user relevance or real image-query relevance. Relative to ESOL, this task provides a setting where the gap between a weak and a strong ranking model is much larger in the final selective power.

\paragraph{MIMIC-IV first-24h LOS.}
The MIMIC-IV task is a 24-hour landmark ICU resource-planning and risk-stratification problem \citep{johnson2023mimiciv}. We retain ICU stays present at 24 hours, set prediction time to ICU admission plus 24 hours, and use only information available by that landmark. The outcome is remaining ICU length of stay, defined as total ICU LOS minus the first day; within each test split, the true target set is the 50\% of stays with the largest remaining LOS. Features include admission-time demographics and administrative covariates plus summaries of first-day physiology, labs, and treatments (vitals, oxygenation and FiO2, neurologic scores, labs, organ function markers, mechanical ventilation, vasopressors, dialysis, fluids, blood products, procedure counts, abnormal-value burden, within-window trends, fluid balance, and SOFA/OASIS-like severity proxies). To avoid leakage, we remove LOS and remaining-LOS fields, ICU discharge time, discharge destination, last care unit, mortality- or discharge-coded outcomes, ICD diagnosis/procedure codes, and any variable recorded after 24 hours; events must occur within the first day, stored chart values must be available by the landmark, and input amounts crossing the cutoff are prorated to the overlap. This follows the standard separation between an observation window and future ICU outcomes used in clinical time-series benchmarks and MIMIC-IV pipelines \citep{harutyunyan2019multitask,gupta2022mimicivpipeline}. We evaluate selective ranking over 1,000 Monte Carlo calibration/test resamplings, aiming not to predict exact discharge day but, after the first ICU day, to flag patients likely to be in the longer half of remaining ICU stays for risk stratification and resource planning.

\subsection{Reproducibility, compute, and asset notes}
\label{subsec:appendix-repro}

\paragraph{Code and data access.}
The supplementary paired result package records \crBH{} and Certified-crBH on identical splits, trained scores, and tie labels. The main benchmark and each certification-budget configuration use 1,000 pairs; the synthetic, nominal-level, target-rank, and model-matching sweeps use 300 pairs per configuration. Primary budgets are $\delta/\alpha=\gamma/\alpha=0.05$. Trial-level records, summary means and MCSE, paired differences, configuration records, and a SHA-256 manifest provide provenance for all empirical tables and figures. The synthetic RankNet code is available at \url{https://anonymous.4open.science/r/crBH-4D5F}; that historical demonstration is separate from the paired evaluations. ESOL uses the processed benchmark table; MIMIC-IV requires official PhysioNet credentialing and is not redistributed. Yummly28K uses real recipe covariates with the semi-synthetic target described above.

For the uncalibrated model top-$k$ baseline, the formal runner sorts test scores in descending order with a stable sort, so score ties follow the stored test-array order; \crBH{} instead uses its recorded randomized score-tie labels. Both use the same randomized outcome ties to define the true test top-$k$.
The locked aggregate retains precision@$k$ but not raw test scores or boundary tie multiplicities. Hence boundary-tie frequencies and a randomized-tie top-$k$ recomputation cannot be recovered for all 12 configurations from these artifacts.

\paragraph{Compute resources.}
All experiments use single-machine training and evaluation; we do not use distributed training, TPU jobs, or multi-node hyperparameter sweeps. RankNet runs on standard PyTorch backends (CPU, CUDA, or Apple MPS), while LambdaMART and RankSVM are lightweight single-machine baselines. \paragraph{Asset licenses and terms of use.}
The released synthetic supplementary code is distributed under the MIT License. ESOL is credited to the original Delaney benchmark \citep{delaney2004esol} and used as a small research benchmark in processed tabular form. The bundled Yummly28K readme states that the dataset was crawled through the Yummly API and should be used only for non-commercial research and/or educational purposes; we follow that restriction and use it only for benchmark evaluation. MIMIC-IV is credited to \citet{johnson2023mimiciv} and is not redistributed: access is restricted to credentialed PhysioNet users under the PhysioNet Credentialed Health Data License 1.5.0 and the PhysioNet Credentialed Health Data Use Agreement 1.5.0.

\section{How does model choice affect power?}
\label{sec:appendix-model-choice}

\subsection{Formal analysis for model-class matching}
\label{subsec:model-matching-appendix}

\paragraph{Model-class matching and the operating cutoff.}
Let $A^\star=\{x:\eta_\tau(x)>c\}$ and $A_S=\{x:S(x)>s\}$. If $g$ is strictly increasing and $\|S-g\circ\eta_\tau\|_\infty\le e$, then
\[
A_S\mathbin\triangle A^\star\subseteq
\{|g(\eta_\tau)-g(c)|\le e+|s-g(c)|\}.
\]
Thus the difference in true-positive mass is at most the probability of this band, and the power difference is at most that probability divided by $\tau$. This accounts for the actual cutoff displacement; a score approximation bound alone does not control a moving selection boundary. The oracle ordering argument is proved in Appendix~\ref{app:oracle}. A margin assumption can supply a rate once the cutoff displacement is controlled. Linear-sparse, threshold-interaction and metric / hidden-anchor geometries motivate the original controlled experiment below.

\subsection{Controlled model-class matching experiment}
\label{subsec:model-choice-experiment}

\begin{figure}[!htbp]
    \centering
    \includegraphics[width=\textwidth]{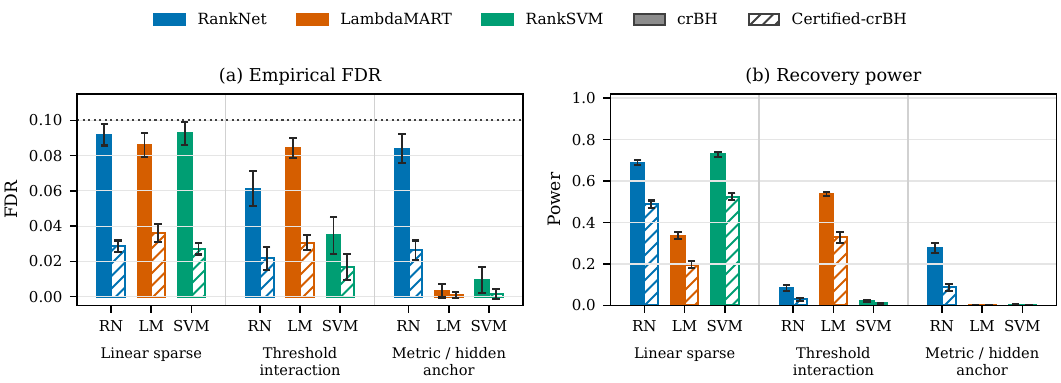}
    \caption{\textbf{Model-class matching for \crBH{} power.} Paired trials compare \crBH{} and the optional Certified-crBH supplement for RankNet (RN), LambdaMART (LM), and RankSVM (SVM) across three synthetic regimes at $\alpha=0.1$. Filled bars denote \crBH{} and hatched bars denote Certified-crBH, which uses $\delta/\alpha=\gamma/\alpha=0.05$. Error bars are $\pm1.96$ Monte Carlo standard errors over 300 trial pairs per configuration; the dotted line is the nominal FDR target.}
    \label{fig:model-class-matching}
\end{figure}

\paragraph{Experimental analysis.}
Figure~\ref{fig:model-class-matching} provides a controlled validation of this theory using the same fitted ranking model and score realization within each paired trial. For raw \crBH{}, RankSVM has the highest power in the linear-sparse regime ($0.728$), LambdaMART in the threshold-interaction regime ($0.537$), and RankNet in the metric / hidden-anchor regime ($0.277$). The other two models make almost no discoveries in the hidden-anchor regime. Thus the power-maximizing ranking model changes with the decision geometry. The optional certificate preserves this qualitative model ordering but reduces power at each fixed model--regime pair; the corresponding powers for the three leading models are $0.523$, $0.328$, and $0.087$.

\FloatBarrier
\section{Additional finite-sample displays for crBH}
\label{sec:crbh-supplement}
\subsection{Controlled sensitivity to ranking quality, calibration size, and target fraction}
\begin{figure}[!htbp]
    \centering
    \includegraphics[width=\textwidth]{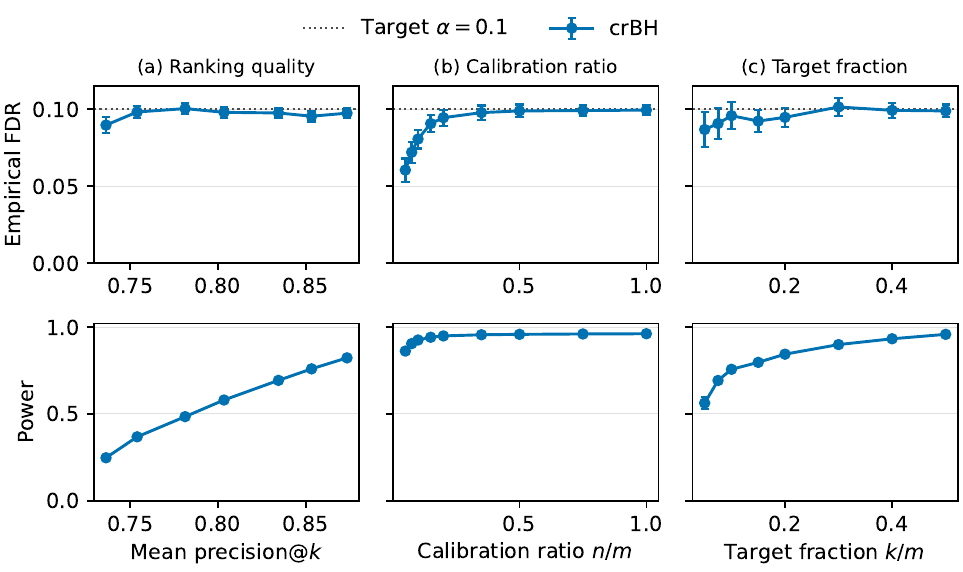}
    \caption{\textbf{Finite-sample empirical sensitivity of \crBH{}.} Columns vary (a) mean precision@$k$, (b) calibration ratio $n/m$, and (c) target fraction $k/m$; the top row shows mean per-run FDP (empirical FDR) and the bottom row shows power. Each point uses 300 Monte Carlo repetitions. Error bars are $\pm1.96$ MCSE; the dotted horizontal line marks the nominal FDR level $\alpha=0.1$. The low-$n/m$ configurations are more conservative.}
    \label{fig:synthetic-sweeps}
\end{figure}

Figure~\ref{fig:synthetic-sweeps} gives the full crBH-only sensitivity analysis referenced in Section~\ref{subsec:experimental-results}. Each panel retains the frozen values and Monte Carlo error bars.

\subsection{Exact rank projection versus a scaled-rank approximation}
\label{subsec:exact-step-ablation}
To isolate the projection shape, set $a=nk/m$ and $c=\lceil a\rceil$ and define the mass-matched scaled-rank step weights for calibration rank $r\in[n]$ by
\[
q_r^{\mathrm{step}}=\begin{cases}
0,&r<c,\\
c-a,&r=c,\\
1,&r>c.
\end{cases}
\]
Their total mass is $\sum_rq_r^{\mathrm{step}}=n-a=n(m-k)/m=\sum_rq_r^\star$. At $n=m$, both reduce to $\1\{r>k\}$. Exact and step use the same trained scores, calibration/test observations, outcome and score tie labels, projected-statistic formula, normalization, and $\pi_0$-corrected BH step-up rule. Thus the comparison changes only the rank-weight shape, not total null-reference mass or the critical value. Unlike uncalibrated model top-$k$, the step comparator uses the same FDR-aware machinery as \crBH{}, but no finite-sample guarantee is claimed for it.

\begin{figure}[!htbp]
    \centering
    \includegraphics[width=\linewidth]{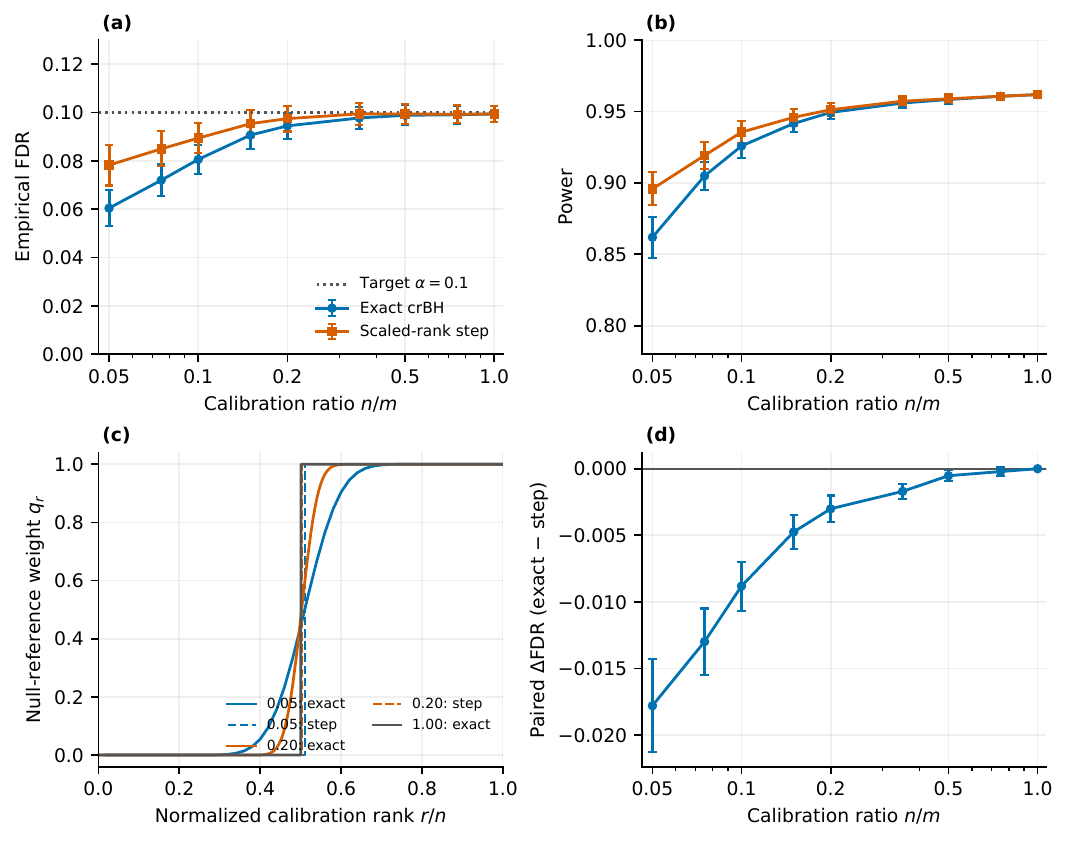}
    \caption{\textbf{Exact versus scaled-rank projection.} Synthetic calibration-ratio sweep, 300 paired trials at each of nine ratios, $m=1000,k=500,\alpha=0.1$. (a) Empirical FDR with nominal target; (b) power; (c) exact and mass-matched step weights against normalized calibration rank for $n/m=0.05,0.20,1.00$ (the two curves coincide at $1.00$); (d) paired exact-minus-step FDR difference. Error bars are $\pm1.96$ MCSE, using paired differences in (d). Both methods share the same step-up rule and differ only in projection weights.}
    \label{fig:exact-step-projection}
\end{figure}

The primary diagnostic reuses the formal synthetic calibration-ratio grid. Calibration sizes are 50, 75, 100, 150, 200, 350, 500, 750, and 1000, with $m=1000,k=500,\alpha=0.1$, one fixed RankSVM model, and 300 paired trials per ratio. At $n/m=0.05$, exact versus step gives FDR $0.0605$ versus $0.0782$ and power $0.8619$ versus $0.8958$: the lower observed FDR comes with lower recovery. The paired exact-minus-step differences are $-0.0178$ FDR (MCSE $0.0018$) and $-0.0339$ power (MCSE $0.0034$). Both gaps shrink across this grid and are exactly zero at $n=m$, as required by the equal-size identity. Figure~\ref{fig:exact-step-projection} displays the weight shapes and full ratio sweep.

Table~\ref{tab:exact-step-public} reports six secondary ESOL and Yummly28K configurations, each with one fixed model and 300 paired resamplings under the formal data, feature, split, and hyperparameter settings. Exact has lower or equal empirical FDR in all six, and lower or equal power in all six; this is a measured tradeoff, not a claim of uniform improvement. These are new paired trials, not a replay of frozen main-table predictions: the original model files were unavailable, and parameter- and split-matched caches differ from frozen model precision in ESOL/RankNet, ESOL/RankSVM, and Yummly28K/RankNet. Model training and finite-dataset uncertainty are not represented by the displayed MCSEs. The exact implementation removes at most $2.1\times10^{-10}$ of numerical total-mass roundoff before comparing the two selectors; all paired mass discrepancies are below $10^{-10}$.

\begin{table}[H]
\centering
\small
\begin{tabular}{llrrrrrr}
\toprule
Dataset & Model & \multicolumn{2}{c}{Exact} & \multicolumn{2}{c}{Scaled step} & \multicolumn{2}{c}{Paired exact $-$ step} \\
 & & FDR & Power & FDR & Power & $\Delta$FDR & $\Delta$Power \\
\midrule
ESOL & RankNet & 0.049 & 0.055 & 0.057 & 0.060 & -0.008 & -0.005 \\
ESOL & LambdaMART & 0.068 & 0.090 & 0.073 & 0.099 & -0.005 & -0.009 \\
ESOL & RankSVM & 0.006 & 0.002 & 0.006 & 0.002 & 0.000 & 0.000 \\
\midrule
Yummly28K & RankNet & 0.083 & 0.391 & 0.087 & 0.399 & -0.004 & -0.008 \\
Yummly28K & LambdaMART & 0.073 & 0.226 & 0.083 & 0.242 & -0.010 & -0.016 \\
Yummly28K & RankSVM & 0.098 & 0.820 & 0.103 & 0.833 & -0.006 & -0.012 \\
\bottomrule
\end{tabular}
\caption{\textbf{Public-data exact-versus-scaled-rank ablation.} Each row uses 300 paired calibration/test resamplings of one fixed trained model at $\alpha=0.1$. Both selectors share scores, ties, total reference mass, and the step-up rule; only projection shape differs. Values are means of per-trial FDP (FDR) and power. Paired MCSEs and mean selection counts are in the machine-readable summary. The fixed models are not always identical to those behind the frozen main table; model-precision alignment is audited separately.}
\label{tab:exact-step-public}
\end{table}

\subsection{Visualization of the selection rule}
\begin{figure}[!htbp]
\centering\includegraphics[width=.65\linewidth]{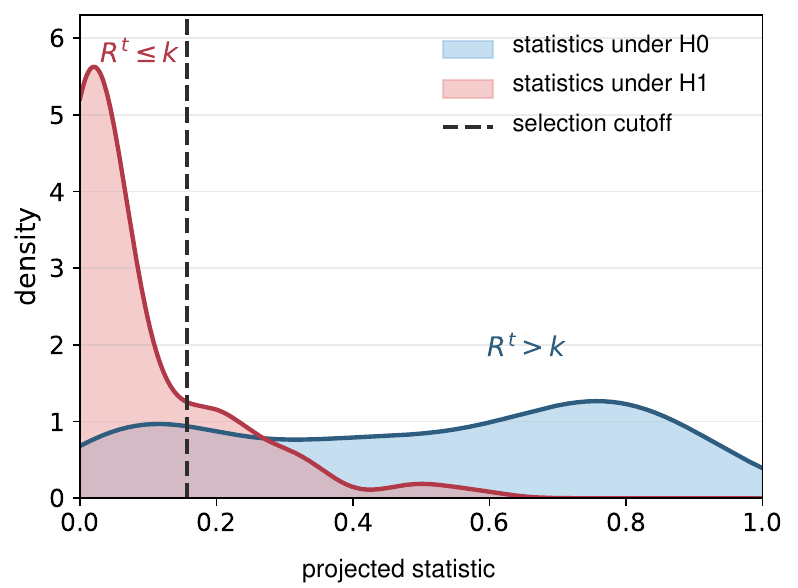}
\caption{\textbf{Visualization of \crBH{} selection rule.} Empirical projected-statistic densities from one ESOL + RankNet repetition are shown for true top-$k$ and non-top-$k$ items.}\label{fig:epbh-selection-demo}
\end{figure}

Figure~\ref{fig:epbh-selection-demo} illustrates how the projected statistics separate true test top-$k$ items from other items in one ESOL/RankNet repetition. The plot illustrates the rule, not an additional validity claim.

\FloatBarrier
\section{Supplementary finite-sample certification experiments}
\label{subsec:cert-empirical-supplement}
These experiments are supplementary to the main empirical study of \crBH{}. They quantify the conservativeness and power cost of replacing the asymptotic procedure by an optional exact finite-sample certificate. All comparisons below reuse paired splits, trained scores, and tie labels; the primary certification budgets are $\delta/\alpha=\gamma/\alpha=0.05$.

\begin{table}[!htbp]
\caption{\textbf{Supplementary comparison with the optional finite-sample certificate across four datasets and three ranking models.} Each configuration uses 1,000 paired Monte Carlo runs with identical splits, trained scores, and tie labels for \crBH{} and Certified-crBH at $\alpha=0.1$. Certified-crBH uses the prespecified budgets $\delta/\alpha=\gamma/\alpha=0.05$. Entries are mean FDP (FDR), mean power, and mean selection count; MCSE measure conditional Monte Carlo uncertainty. Yummly28K uses the artificial hidden-anchor target.}
\label{tab:paired-certification}
\centering
\small
\begin{tabular}{@{}llrrrrrr@{}}
\toprule
Dataset & Model & \multicolumn{3}{c}{\crBH} & \multicolumn{3}{c}{Certified-crBH} \\
\cmidrule(lr){3-5}\cmidrule(lr){6-8}
 & & FDR & Power & \#Sel. & FDR & Power & \#Sel. \\
\midrule
Synthetic & RankNet & 0.0970 & 0.9339 & 518.3 & 0.0394 & 0.8413 & 438.6 \\
 & LambdaMART & 0.0938 & 0.4721 & 263.3 & 0.0544 & 0.3498 & 186.9 \\
 & RankSVM & 0.0974 & 0.9586 & 532.3 & 0.0349 & 0.8771 & 455.1 \\
\midrule
ESOL & RankNet & 0.0442 & 0.0490 & 6.4 & 0.0113 & 0.0086 & 1.1 \\
 & LambdaMART & 0.0645 & 0.0873 & 10.4 & 0.0239 & 0.0353 & 4.1 \\
 & RankSVM & 0.0034 & 0.0012 & 0.2 & 0.0009 & 0.0003 & 0.1 \\
\midrule
Yummly28K & RankNet & 0.0875 & 0.3982 & 45.4 & 0.0442 & 0.2838 & 30.4 \\
 & LambdaMART & 0.0706 & 0.2173 & 25.3 & 0.0141 & 0.0557 & 6.1 \\
 & RankSVM & 0.0962 & 0.8207 & 92.6 & 0.0202 & 0.5639 & 58.0 \\
\midrule
MIMIC-IV & RankNet & 0.1001 & 0.2855 & 2375.6 & 0.0816 & 0.2063 & 1683.2 \\
 & LambdaMART & 0.0994 & 0.0521 & 435.9 & 0.0835 & 0.0368 & 302.9 \\
 & RankSVM & 0.0994 & 0.2189 & 1821.3 & 0.0809 & 0.1171 & 957.1 \\
\bottomrule
\end{tabular}
\end{table}

\begin{figure}[tbp]
\centering
\includegraphics[width=\textwidth]{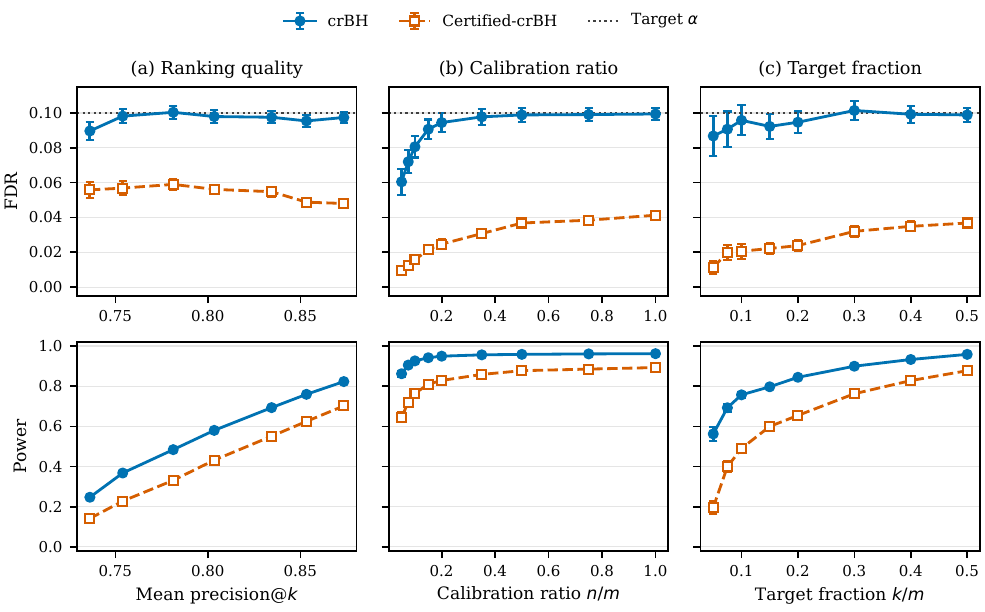}
\caption{\textbf{Supplementary paired synthetic sensitivity.} Across ranking quality, calibration ratio $n/m$, and target fraction $k/m$, the top row shows empirical FDR and the bottom row power for \crBH{} and Certified-crBH. Each configuration has 300 paired Monte Carlo repetitions; error bars are $\pm1.96$ MCSE and the dotted horizontal line is the nominal FDR level $\alpha=0.1$. The certified procedure uses the prespecified budgets $\delta/\alpha=\gamma/\alpha=0.05$.}
\label{fig:synthetic-sweeps-certified}
\end{figure}

\begin{figure}[tbp]
\centering
\includegraphics[width=\textwidth]{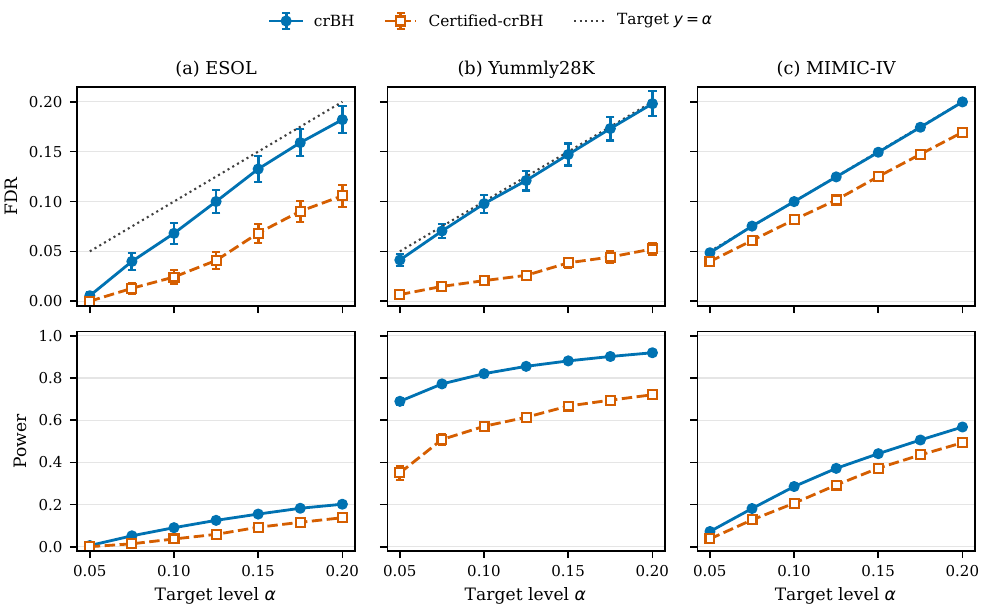}
\caption{\textbf{Supplementary paired nominal-level sweep.} ESOL/LambdaMART, Yummly28K/RankSVM, and MIMIC-IV/RankNet show empirical FDR (top) and power (bottom) for \crBH{} and Certified-crBH as $\alpha$ varies. Each configuration has 300 paired Monte Carlo repetitions with $\pm1.96$ MCSE error bars; the dotted diagonal is the nominal FDR reference $y=\alpha$. The certified procedure uses $\delta/\alpha=\gamma/\alpha=0.05$.}
\label{fig:alpha-sweep-certified}
\end{figure}

\begin{figure}[tbp]
\centering
\includegraphics[width=0.84\linewidth]{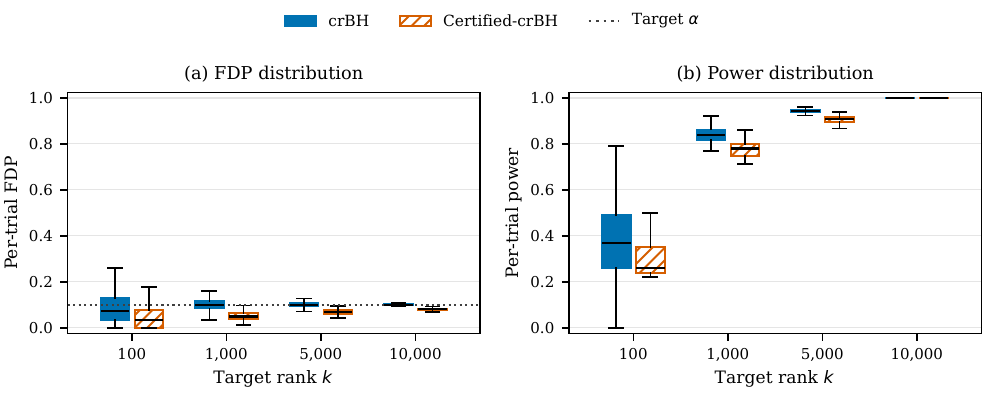}
\caption{\textbf{Supplementary Yummly28K target-size sweep.} Paired Yummly28K/RankNet trials (300 pairs at each of four $k$ values) show per-trial FDP and power for \crBH{} and Certified-crBH at $\alpha=0.1$ and $\delta/\alpha=\gamma/\alpha=0.05$. Boxes use $1.5$-IQR whiskers; hidden fliers remain in all summaries. The horizontal $\alpha$ line is a nominal FDR reference, not a per-trial FDP bound.}
\label{fig:yummly-k-sweep-certified}
\end{figure}

The paired main benchmark in Table~\ref{tab:paired-certification} shows heterogeneous power costs. For example, Synthetic/RankSVM power changes from $0.9586$ for \crBH{} to $0.8771$ after certification, while Yummly28K/RankSVM changes from $0.8207$ to $0.5639$. Figures~\ref{fig:synthetic-sweeps-certified}--\ref{fig:yummly-k-sweep-certified} display the corresponding sensitivity and target-size comparisons. These empirical costs do not alter the finite-sample guarantee of Theorem~\ref{thm:cert-finite} or establish a finite-sample guarantee for raw \crBH{}.

\subsection{Certification-budget sensitivity}
\label{subsec:cert-budget-sensitivity}
\begin{figure}[tbp]
\centering
\includegraphics[width=0.78\linewidth]{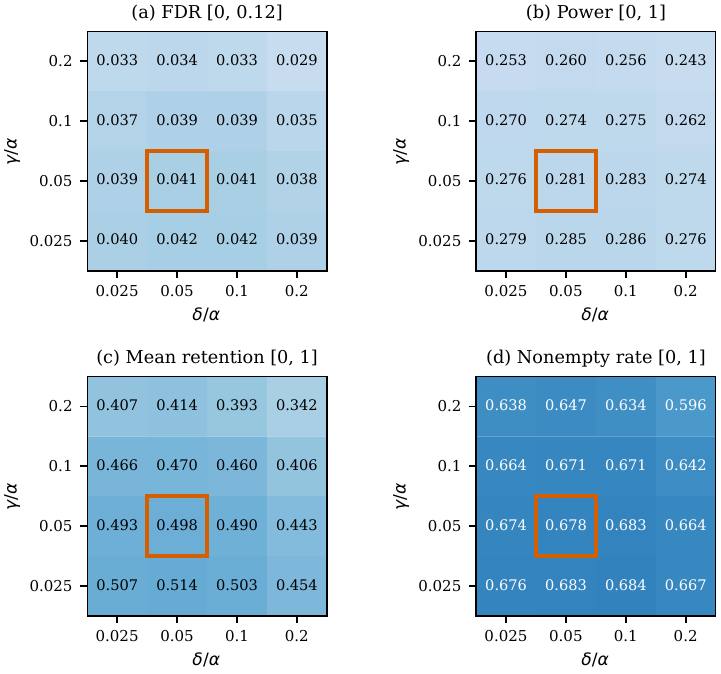}
\caption{\textbf{Certification-budget sensitivity.} Certified-crBH empirical FDR, power, mean retention, and nonempty frequency averaged equally over the 12 main dataset--model configurations, with 1,000 paired runs per configuration and cell at $\alpha=0.1$. Axes show $\delta/\alpha$ and $\gamma/\alpha$; orange outlines mark the prespecified $0.05/0.05$ primary setting. The four panels use the explicitly labelled color ranges.}
\label{fig:cert-budget-sensitivity}
\end{figure}

The primary $0.05/0.05$ setting was fixed before inspecting these sensitivity results. Figure~\ref{fig:cert-budget-sensitivity} varies $\delta/\alpha$ and $\gamma/\alpha$ independently over $\{0.025,0.05,0.10,0.20\}$. Each grid cell pools 1,000 paired runs from each of the 12 dataset--model configurations, so the displayed averages weight configurations equally. These summaries describe this finite collection of tasks, not a common population estimand. Both budgets change the empirical recovery and abstention patterns; the sensitivity grid is not used to select new primary parameters.

\subsection{Certification retention across datasets and models}
\label{subsec:cert-retention}
We summarize retention as $R_{\mathrm{cert}}/\max(R_{\mathrm{raw}},1)$ alongside exact-equality and nonempty frequencies. Retention is zero when the raw output is empty, while exact equality then holds automatically. Thus high unconditional equality frequency need not mean that useful nonempty selections are preserved. Synthetic/RankSVM and Synthetic/RankNet have mean retention $0.8551$ and $0.8464$. In contrast, ESOL/RankSVM has exact equality frequency $0.993$, but raw and certified nonempty frequencies are only $0.007$ and $0.002$, respectively; their mean counts are $0.229$ and $0.059$. Conditional on a nonempty raw output, the certified output is nonempty in $2/7$ of those runs. This explains why retention, abstention, and selection counts must be interpreted together.
\begin{figure}[tbp]
\centering
\includegraphics[width=\linewidth]{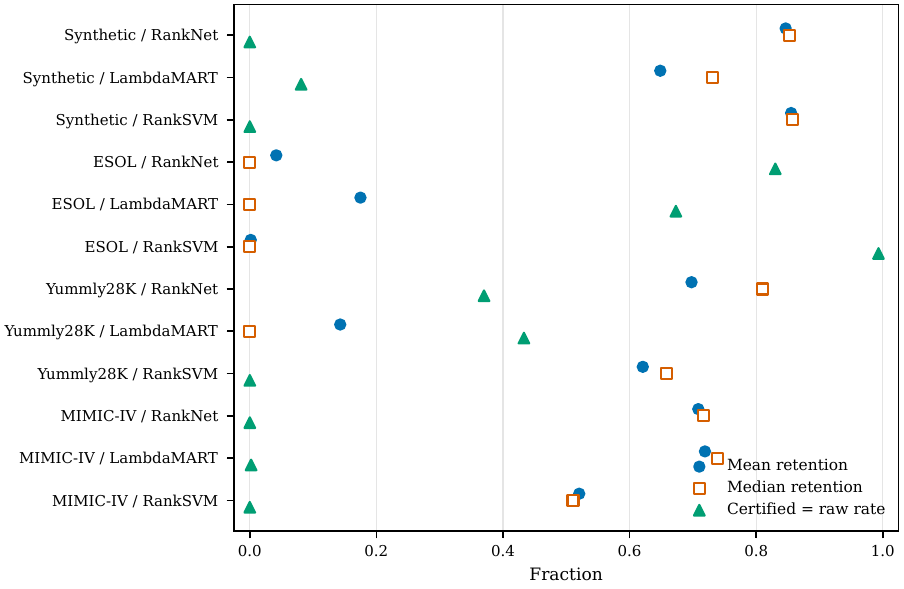}
\caption{\textbf{Retention and equality measure different aspects of certification.} Main paired benchmark, 1,000 runs per dataset--model configuration, $\alpha=0.1$ and $\delta/\alpha=\gamma/\alpha=0.05$. Points show mean and median retention and the probability that certified and raw outputs coincide. Empty raw outputs contribute zero retention but count as exact equality.}
\label{fig:cert-retention}
\end{figure}

\section{Details of the optional finite-sample certificate}\label{app:cert-details}
If $\alpha\ge\pi=(m-k)/m$, the certificate returns all items. Otherwise prespecify $\delta,\gamma>0$ with $\delta+\gamma<\alpha$, set $\lambda=\alpha-\delta-\gamma$ and $r_0=\lceil m/[\lambda(n+1)]\rceil$, and return the empty set if $r_0>m$. The budgets depend only on $n,m,k,\alpha$ or independent training/validation information. For $r_0\le m$, choose the largest $h$ whose exact beta-binomial overshoot bound $\epsilon_h(r_0)$ is at most $\delta$.

For the nontrivial branch $r_0\le m$, let $B_0=0$ and $B_h\sim\mathrm{BetaBinomial}(m,h,n-h+1)$ for $h=1,\ldots,n$. The exact overshoot bound used to choose the largest feasible $h$ is

\begin{equation}\label{ra:eq:epsilon}
\epsilon_h(r_0)=\Ebb\min\left\{1,\frac{(B_h-k)_+}{r_0}\right\}
=\frac1{r_0}\sum_{\ell=1}^{r_0}\Pbb(B_h\ge k+\ell).
\end{equation}
The zero boundary is always feasible. Form the hardened weights and projected statistics

\begin{equation}\label{eq:cert-stat}
w_i^{\rm cert}=\max\{q_i^\star,\1\{R_i^c>h\}\},\qquad
 a_j^{\rm core}=\frac{1+\sum_iw_i^{\rm cert}\1\{\bar S_i^c>\bar S_j^t\}}{n+1}.
\end{equation}

For decreasing test scores $s_{(1)},\ldots,s_{(m)}$, the hardened core step-up count is

\begin{equation}\label{ra:eq:stepup}
\widehat r=\max\left(\left\{r\in\{1,\ldots,m\}:
1+\sum_iw_i^{\rm cert}\1\{\bar S_i^c>s_{(r)}\}
\le\lambda(n+1)r/m\right\}\cup\{0\}\right).
\end{equation}
If $R_{\rm crBH}$ is the raw proposal count, expand only within that proposal:

\begin{equation}\label{eq:cert-expansion}
R_{\rm cert}=\min\left\{R_{\rm crBH},\left\lfloor\frac{R_{\rm core}}{1-\gamma}\right\rfloor\right\}.
\end{equation}

Put $R_{\rm core}=\widehat r$ if $\widehat r\ge r_0$, and zero otherwise. The leading one in the numerator implies this intrinsic minimum count for a nonempty passing prefix. The core is an internal certification construction, not an additional proposed method. Algorithm~\ref{alg:certified} states the full procedure, including the all-selection and empty branches.

\begin{algorithm}[tbp]
\caption{Certified-crBH}\label{alg:certified}
\begin{algorithmic}[1]
\Require Inputs of Algorithm~\ref{alg:ep_bh}, common score tie labels, prespecified $\delta,\gamma>0$ with $\delta+\gamma<\alpha$ for the nontrivial branch.
\State $\pi\gets(m-k)/m$.
\If{$\alpha\ge\pi$}\State \Return all test items.\EndIf
\State $\lambda\gets\alpha-\delta-\gamma$; $r_0\gets\lceil m/[\lambda(n+1)]\rceil$.
\If{$r_0>m$}\State \Return $\varnothing$.\EndIf
\State Compute the original $q_i^\star$ and raw proposal $\widehat S_{\rm crBH}$ by Algorithm~\ref{alg:ep_bh} with the same score order.
\State Choose $h\gets\max\{0\le h\le n:\epsilon_h(r_0)\le\delta\}$ using \eqref{ra:eq:epsilon}.
\State Form $w_i^{\rm cert}$ by \eqref{eq:cert-stat} and compute $\widehat r$ by \eqref{ra:eq:stepup}.
\State $R_{\rm core}\gets\widehat r\,\1\{\widehat r\ge r_0\}$; $R_{\rm crBH}\gets|\widehat S_{\rm crBH}|$.
\State $R_{\rm cert}\gets\min\{R_{\rm crBH},\lfloor R_{\rm core}/(1-\gamma)\rfloor\}$.
\State \Return the first $R_{\rm cert}$ test items in decreasing tie-broken score order.
\end{algorithmic}
\end{algorithm}

\begin{corollary}[Certification is asymptotically first-order free]\label{cor:cert-free}
In the iid regime of Theorem~\ref{thm:asymptotic}, suppose $\delta_{n,m},\gamma_{n,m}\to0$, $\delta_{n,m}+\gamma_{n,m}<\alpha$,
$\log(1/\delta_{n,m})=o(\min(n,m))$, and $z_<=z_\le=z^*>0$. Use the intrinsic floor (which satisfies $r_0/m\to0$). Then
\[
\frac{R_{\rm core}}m,\ \frac{R_{\rm cert}}m,\ \frac{R_{\rm crBH}}m\xrightarrow{P}z^*,\qquad
\Power_{\rm cert}\to\frac{A_\tau(z^*)}{\tau},\qquad
\FDR_{\rm cert}\to\alpha.
\]
\end{corollary}
This first-order statement does not assert equal finite-sample power. Its proof is in Appendix~\ref{app:cert-proof}.

\section{Exact rank projection}\label{subsec:proof-exact-weight}
\begin{proof}[Proof of Theorem~\ref{thm:exact-weight}]
For $n\le m$, choose uniformly a size-$n$ subset $A$ of the $m$ ordered slots. The $r$th calibration rank is mapped to the $r$th ordered element of $A$. Let $H=|A\cap\{1,\ldots,k\}|$. Then $H\sim\mathrm{Hypergeom}(m,k,n)$, and that element is outside the first $k$ slots exactly when $H<r$. Summing its mass gives the first finite sum. In particular, $n=m$ makes $H=k$ deterministically and $q_r^\star=\1\{r>k\}$.

For $n>m$, merge $n$ calibration labels and $m-1$ competitor labels in a uniform order. Conditional on a specified item's internal calibration rank $r$, it occupies the $r$th calibration slot. Its rank among itself and the competitors exceeds $k$ exactly when at least $k$ competitors precede it. Equivalently, at most $r-1$ calibration labels occur among the first $r+k-1$ merged positions. Their count has distribution $\mathrm{Hypergeom}(n+m-1,n,r+k-1)$, giving the second sum with the stated support.

For the mass identity in this second regime, assume $k<m$ and let $H$ be the number of calibration labels before the $k$th competitor. The same event is $H<r$, and uniform arrangements give
\[
\Pbb(H=a)=\frac{\binom{a+k-1}{a}\binom{n-a+m-k-1}{n-a}}{\binom{n+m-1}{n}},\quad 0\le a\le n.
\]
This is $\mathrm{BetaBinomial}(n,k,m-k)$, with $\Ebb H=nk/m$. For $n\le m$, the hypergeometric $H$ also has this mean. In either case,
\[
\sum_{r=1}^n q_r^\star=\Ebb\sum_{r=1}^n\1\{H<r\}=n-\Ebb H=n(m-k)/m.
\]
The calibration ranks permute $1,\ldots,n$, so the same identity holds over items. If $k=m$, both projection constructions put every item inside the top-$m$ universe and all weights are zero; the identity remains valid without invoking a beta distribution with a zero parameter.

These are probabilities under the stated auxiliary constructions, conditional on internal rank, not posterior null probabilities conditional on calibration scores or the entire observed sample. In particular the whole-pool augmentation used for $n\le m$ is not the replacement-competitor construction used for $n>m$.
\end{proof}

\section{Asymptotic FDR and power proofs}\label{app:asymptotic}
\begin{lemma}[Average projection error]\label{lem:projection-error}
If $H\in\{0,\ldots,n\}$ and $q_r=\Pbb(H<r)$, then for every integer $a\in\{0,\ldots,n\}$,
\[
\sum_{r=1}^n|q_r-\1\{r>a\}|=\Ebb|H-a|.
\]
For $m>1$ and $a=\lfloor n\tau_m\rfloor$, the original piecewise weights therefore satisfy
\[
\frac1n\sum_r|q_r^\star-\1\{r>a\}|\le b_{n,m},\qquad
b_{n,m}^2=\frac1{n^2}+\begin{cases}
\displaystyle\tau_m(1-\tau_m)\frac{m-n}{n(m-1)},&n\le m,\ m>1,\\
\displaystyle\tau_m(1-\tau_m)\frac{n+m}{n(m+1)},&n>m.
\end{cases}
\]
In the asymptotic regime $b_{n,m}\to0$, without a restriction on $n/m$.
\end{lemma}
\begin{proof}
For fixed $H$, the number of indices $r\le a$ with $H<r$, plus the number $r>a$ with $H\ge r$, is $|H-a|$. Taking expectations proves the identity. Apply $\Ebb|H-a|\le\sqrt{\operatorname{Var}(H)+(\Ebb H-a)^2}$ to the two distributions in the proof of Theorem~\ref{thm:exact-weight}. Their means equal $n\tau_m$ and their variances are respectively $n\tau_m(1-\tau_m)(m-n)/(m-1)$ and $n\tau_m(1-\tau_m)(n+m)/(m+1)$. The squared mean discrepancy is at most one. The first normalized variance is at most $1/(4n)$ and the second at most $(1/n+1/(m+1))/4$.
\end{proof}

\begin{proof}[Proof of Theorem~\ref{thm:asymptotic}]
\textit{Population labels.} Write $Z_{i,m}=\1\{W_{Y,i}^c\ge\tau_m\}$ and $Z_i=\1\{W_{Y,i}^c\ge\tau\}$. Both $\{R_i^c>a\}$ and $\{Z_{i,m}=1\}$ are lower sets in the same outcome order, so their symmetric difference has size $|n-a-\sum_iZ_{i,m}|$. The sum is binomial with parameters $n,1-\tau_m$. Thus
\begin{equation}\label{eq:raw-l1}
\Ebb\frac1n\sum_i|q_i^\star-Z_i|
\le b_{n,m}+\sqrt{\tau_m(1-\tau_m)/n}+n^{-1}+|\tau_m-\tau|\to0.
\end{equation}
The last term follows from the uniform outcome transform even at atoms. This does not assume independence of the internal ranks or of the weights. Markov's inequality gives convergence of the average error in probability.

\textit{Uniform tails.} Put $Q_n(z)=n^{-1}\sum_iq_i^\star\1\{U_{S,i}^c<z\}$. Its uniform distance to the empirical null sub-CDF is at most the error in \eqref{eq:raw-l1}. That empirical sub-CDF converges uniformly to $N_\tau$: on a fixed grid $j/J$, apply the law of large numbers and a finite union bound; between grid points monotonicity and the 1-Lipschitz population sub-CDF bound the error by the grid error plus $1/J$. First choose $J$ large, then increase sample sizes. The same argument applies to the test score CDF and its null and alternative sub-CDFs. Strict versus weak empirical comparisons differ by at most $1/n$ or $1/m$, since the randomized quantiles have no ties. Hence
\[
\sup_z|Q_n(z)-N_\tau(z)|=o_P(1),\qquad
\sup_{1\le r\le m}|U^t_{(r)}-r/m|=o_P(1).
\]
The second assertion follows by evaluating the test empirical CDF at its order statistics. Since $N_\tau$ is Lipschitz, at all candidate prefixes simultaneously,
\begin{equation}\label{eq:raw-uniform}
\sup_{1\le r\le m}\left|n^{-1}\left[1+\sum_iq_i^\star\1\{\bar S_i^c>s_{(r)}\}\right]-N_\tau(r/m)\right|=o_P(1).
\end{equation}
The leading constant contributes exactly $1/n$ and has not been removed from the algorithm.

\textit{Pool-dependent target.} The true test-null set and $\{j:W_{Y,j}^t\ge\tau\}$ are lower sets of sizes $m-k$ and $\sum_j\1\{W_{Y,j}^t\ge\tau\}$. Their symmetric difference, divided by $m$, converges in probability to zero by the law of large numbers and $\tau_m\to\tau$. Combining this with the uniform empirical sub-CDF bounds and the order-statistic bound proves
\begin{equation}\label{eq:target-uniform}
\sup_{0\le r\le m}|V(r)/m-N_\tau(r/m)|=o_P(1),\qquad
\sup_{0\le r\le m}|TP(r)/m-A_\tau(r/m)|=o_P(1).
\end{equation}
This explicitly controls the empirical top-$k$ target, rather than identifying it with a population null.

\textit{Step-up brackets.} Eventually $\alpha<\pi_m=1-\tau_m$. By the exact mass identity the raw critical value divided by $n$ is $\alpha(1+1/(n\pi_m))r/m$, which converges uniformly to $\alpha r/m$. For $g(z)=N_\tau(z)-\alpha z$, any strict feasible point $g(z)<0$ has a nearby grid prefix $r_m/m\to z$ that passes with probability tending to one, by \eqref{eq:raw-uniform}. If $z_<-\eta>0$, choose such a point above $z_<-\eta$; otherwise the lower bracket is automatic. On the compact interval $[z_\le+\eta,1]$, when nonempty, $g$ has a strictly positive minimum. The uniform approximation excludes every passing prefix there with probability tending to one. This proves the upper bracket. Monotonicity and continuity of $A_\tau$, \eqref{eq:target-uniform}, and $k/m\to\tau$ give the realized-power brackets. Boundedness of $TP/k$ gives the expectation brackets.

\textit{Stable positive boundary.} If $z_<=z_\le=z^*>0$, the brackets give $R/m\to_P z^*$. Since $N_\tau(1)=1-\tau>\alpha$, $z^*<1$. Continuity and maximality of the feasible boundary imply $N_\tau(z^*)=\alpha z^*$: a strict inequality would extend feasibility to its right. Equation~\eqref{eq:target-uniform} implies $V/m\to_P N_\tau(z^*)$ and $TP/m\to_P A_\tau(z^*)$. Division is valid on an event of probability tending to one on which $R/m\ge z^*/2$. Therefore FDP converges in probability to $\alpha$ and realized power to $A_\tau(z^*)/\tau$. Both are bounded by one, yielding the expected FDR and power limits. No claim is made by dividing at a vanishing boundary.
\end{proof}

\section{Exact finite-sample counterexample}\label{app:counterexample}
\newcounter{postCounterexampleTheorem}
\setcounter{postCounterexampleTheorem}{\value{theorem}}
\setcounter{theorem}{\numexpr\value{rawCounterexampleNumber}-1\relax}
\begin{proposition}[No universal finite-sample FDR control for crBH]\label{prop:raw-counterexample}
There is a jointly exchangeable, continuous-outcome construction with $n=4,m=3,k=1$ and $\alpha=20/33$ for which Algorithm~\ref{alg:ep_bh} has
\[
\FDR=\frac{64}{105}=\frac{20}{33}+\frac4{1155}>\alpha.
\]
\end{proposition}
\setcounter{theorem}{\value{postCounterexampleTheorem}}

\subsection*{Proof of Proposition~\ref{prop:raw-counterexample}}
\begin{proof}
Order seven underlying units by decreasing outcome and give them fixed scores
\[
(1,4,5,6,2,7,3).
\]
Apply a uniform random permutation before assigning four
calibration and three test positions. Independent continuous perturbations of
size less than $1/4$ can be added to outcome levels separated by one, so the
outcomes are continuous and their ordering does not change. The construction
is jointly exchangeable. The crBH weights are
$(1/3,3/5,4/5,14/15)$ and its BH level is $10/11$.
Among the $\binom74=35$ calibration subsets, the pairs $(R,V)$ have counts
$7,2,6,20$ for $(0,0),(1,1),(2,2),(3,2)$, respectively. Thus
\[
\raFDR=\frac{2+6+20(2/3)}{35}=\frac{64}{105}
=\frac{20}{33}+\frac4{1155}.
\]
The accompanying verifier reproduces this calculation with rational arithmetic.
This counterexample concerns the crBH rule under joint exchangeability; it does not
assert failure at $\alpha=0.1$ or for every i.i.d. distribution.
\end{proof}

\section{Finite-Sample Certification Proofs}\label{app:finite-proofs}
\subsection{Certification boundary rank distribution}
For $h\ge1$, let $\theta_h$ be the $h$th largest augmented calibration outcome and let $B_h=\#\{j:\widetilde Y_j^t>\theta_h\}$. Set $\theta_0=+\infty$ and $B_0=0$. These numerical boundary values are proof objects, not required algorithm inputs. All comparisons use the strict augmented outcome order from Section~\ref{sec:problem-setup}.
\begin{lemma}[Certification boundary exceedance distribution]\label{ra:lem:boundary-law}
For $h\ge1$,
\[
B_h\sim\raBB(m,h,n-h+1),\quad
\raProb(B_h=b)=
\frac{\binom{h+b-1}{b}\binom{n-h+m-b}{m-b}}{\binom{n+m}{m}},
\quad b=0,\ldots,m.
\]
For $h=0$, $B_h=0$. Moreover,
\[
\raE B_h=\frac{mh}{n+1},\qquad
\operatorname{Var}(B_h)=mp_h(1-p_h)\frac{n+m+1}{n+2},
\quad p_h=\frac{h}{n+1}.
\]
\end{lemma}
\begin{proof}
Conditional on the unordered pooled observations, their calibration/test labels
are uniformly distributed in the decreasing outcome order. For $B_h=b$, the
$h$th calibration label occupies position $h+b$. Choose the $b$ preceding test
positions and then the remaining test positions. This gives the displayed
mass. Its moments are the beta-binomial moments, or follow by the equivalent
representation $P\sim\mathrm{Beta}(h,n-h+1)$ and
$B_h\mid P\sim\mathrm{Binomial}(m,P)$.
\end{proof}
\subsection{Step-up and boundary control}
The following lemma makes the dependence argument explicit. Its leave-one-out
construction is related to the exchangeability proof in \citet{jin2023selection}; we give the proof needed here, including the additional
reference term and the random-boundary conditioning.

\begin{lemma}[A direct step-up inequality]\label{ra:lem:direct}
Consider $l$ null reference scores $C$ and $m$ test scores $T_1,\ldots,T_m$.
Conditional on a side environment, let the null test index set $\mathcal H$ have
fixed size $M$. For every $j\in\mathcal H$, suppose $C$ and $T_j$ are
exchangeable conditional on the other test scores and that environment.
Let $u$ be a fixed nonnegative, nonincreasing function and $D>0$ a fixed
constant, invariant under these null-reference permutations. Define
\[
a_j=\frac{1+\sum_{z\in C}\raind\{z>T_j\}+u(T_j)}D.
\]
With independent tie-breaking, the BH step-up rule at level $\lambda$ obeys
\[
\raE\left[\frac{|\widehat S\cap\mathcal H|}{|\widehat S|\vee1}
\,\middle|\,\text{side environment}\right]
\le\lambda\frac{D}{l+1}\frac{M}{m}.
\]
No PRDS or marginal p-value validity condition is asserted or needed.
\end{lemma}
\begin{proof}
Let $R=|\widehat S|$ be the selection count of the unmodified BH step-up rule defined in this lemma. Fix $j\in\mathcal H$. Set coordinate $j$ to zero and, for $\ell\ne j$, define
\[
a_\ell^{(j)}=
\frac{\sum_{z\in C\cup\{T_j\}}\raind\{z>T_\ell\}+u(T_\ell)}D.
\]
Let $R_j\ge1$ be the BH count for this modified vector.
On the event that $j$ is selected by the unmodified BH step-up rule defined in this lemma, a coordinate with
$T_\ell<T_j$ is unchanged, whereas one with $T_\ell>T_j$ is reduced by $1/D$.
In the latter case monotonicity gives $a_\ell\le a_j$, so this coordinate was
already selected. Lowering only selected coordinates does not alter a BH count:
all order statistics beyond the original count are unchanged. Therefore
$R=R_j$ whenever $j$ is selected by the unmodified rule.

Condition further on the unordered scores $C\cup\{T_j\}$ and the other test
scores. The modified vector, and hence $R_j$, is invariant and fixed. By
exchangeability,
\[
K_j=1+\sum_{z\in C}\raind\{z>T_j\}
\]
is uniform on $\{1,\ldots,l+1\}$, while $a_j\ge K_j/D$. Consequently,
\begin{align*}
\raE\left[\frac{\raind\{j\in\widehat S\}}{R\vee1}
\,\middle|\,\text{invariant environment}\right]
&\le \frac1{R_j}
\raProb\left(K_j\le\frac{\lambda D R_j}{m}
\,\middle|\,\text{invariant environment}\right)\\
&\le\frac{\lambda D}{m(l+1)}.
\end{align*}
The last inequality also holds when the threshold exceeds $l+1$.
Summing over $j\in\mathcal H$ and removing the additional conditioning proves
the claim. Exact equality with a BH critical value creates no difficulty.
\end{proof}

\begin{theorem}[Certification-core FDR bound]\label{ra:thm:finite}
Under Assumption~\ref{ass:exchangeability}, fix $h\in\{0,\ldots,n\}$, $0<\lambda<1$ and $r_0\in\{1,\ldots,m\}$ independently of the realized
calibration/test scores, or as deterministic functions of $n,m,k,\alpha$.
Assign arbitrary fixed weights $q_1,\ldots,q_h\in[0,1]$ to the top $h$
calibration ranks and weight one to every lower calibration rank. Use
\eqref{ra:eq:stepup} and the minimum-size rule. Then
\begin{equation}\label{ra:eq:main-bound}
\raFDR_{\rm top\text{-}k}\le\lambda+\epsilon_h(r_0).
\end{equation}
In particular, the certification core with $\epsilon_h(r_0)\le\delta$ has FDR at most $\lambda+\delta$.
\end{theorem}
\begin{proof}
First consider the boundary null set $\mathcal H_h=\{j:Y_j^t\le\theta_h\}$.
Conditional on the unordered pooled observations, the identity of the boundary,
the identities and ranks of all upper calibration units (including the boundary),
the calibration/test allocation of units above the boundary, and the test index
positions belonging to $\mathcal H_h$, the below-boundary units are still
uniformly allocated to $n-h$ calibration and $m-B_h$ test positions.
For $h=0$, the upper environment is empty and all calibration units are references. For $h=n$, there are zero lower calibration references, and the lemma still applies with $l=0$.
Swapping a below-boundary test unit with a below-boundary calibration unit preserves
the conditioned environment. The $h$ upper calibration points and their rank
weights remain fixed. They contribute the function
\[
u(s)=\sum_{R_i^c\le h}q_{R_i^c}\raind\{\bar S_i^c>s\},
\]
which is nonnegative and nonincreasing. Apply Lemma~\ref{ra:lem:direct} with
$l=n-h$, $M=m-B_h$, and $D=n+1$ to obtain the conditional boundary-FDR bound
\[
\lambda\frac{n+1}{n-h+1}\frac{m-B_h}{m}.
\]
By Lemma~\ref{ra:lem:boundary-law}, its expectation is exactly $\lambda$.
Replacing an output of size less than $r_0$ by the empty set only decreases
boundary FDP. Hence $\raFDR_{\theta_h}\le\lambda$ after the size rule as well.

If $B_h\le k$, every test-pool top-$k$ null is a boundary null. If $B_h>k$,
there are precisely $B_h-k$ additional possible nulls above the boundary.
Every nonempty output has size at least $r_0$, so pathwise
\[
\raFDP_{\rm top\text{-}k}\le\raFDP_{\theta_h}
+\min\left\{1,\frac{(B_h-k)_+}{r_0}\right\}.
\]
Taking expectations proves \eqref{ra:eq:main-bound}. No independence between $B_h$
and the selection set is used.
\end{proof}

\begin{remark}[The role of tuning]
The score model and tuning may be chosen using independent training data,
provided joint calibration/test exchangeability holds conditional on that
information. Selecting $h$, $\delta$, or $r_0$ to maximize discoveries on the
current calibration/test split is not covered. The largest feasible $h$ in
\eqref{ra:eq:epsilon} is a deterministic, distribution-free computation, and
requires no such data-dependent optimization.
\end{remark}

\section{From the certification core to Certified-crBH}\label{app:cert-proof}
\begin{proof}[Proof of Theorem~\ref{thm:cert-finite}]
If $\alpha\ge\pi$, selecting all items has FDP exactly $\pi\le\alpha$ for every sample. Otherwise $0<\pi<1$, $0<\gamma<1$, and $\lambda=\alpha-\delta-\gamma>0$. If $r_0>m$, both the core and final output are empty and FDR is zero.

Suppose $r_0\le m$. At calibration ranks above the boundary the certification weights are the deterministic values $q_r^\star\in[0,1]$, and at ranks below the boundary they equal one. Thus Theorem~\ref{ra:thm:finite} applies directly to this core, with the same $h,\lambda,r_0$, giving
\[
\FDR_{\rm core}\le\lambda+\epsilon_h(r_0)\le\lambda+\delta=\alpha-\gamma.
\]
Here the numerical boundary is only a proof object; the algorithm uses internal ranks and the exactly computed rank distribution. The choice of $h$ is independent of the realized observations.

For completeness, the subset argument uses the actual two normalizations. Since $\sum_iq_i^\star=n\pi$ and $\alpha<\pi$, the raw BH critical value for its unnormalized numerator is
\[
(1+n\pi)\frac{\alpha}{\pi}\frac rm
=\alpha\left(n+\frac1\pi\right)\frac rm.
\]
The core numerator is at least the raw numerator because $w_i^{\rm cert}\ge q_i^\star$. Also
\[
\alpha\left(n+\frac1\pi\right)-\lambda(n+1)
=(\delta+\gamma)(n+1)+\alpha(1/\pi-1)>0.
\]
Therefore every passing core prefix passes the raw inequality. Taking maxima over all prefixes and then applying the core floor gives $R_{\rm core}\le R_{\rm crBH}$. Both sets are prefixes of the same tie-broken score order, so this is set inclusion, not merely a count comparison.

Because $R_{\rm core}$ is an integer and $0<\gamma<1$,
$\lfloor R_{\rm core}/(1-\gamma)\rfloor\ge R_{\rm core}$. Consequently \eqref{eq:cert-expansion} yields
\[
R_{\rm core}\le R_{\rm cert}\le R_{\rm crBH},\qquad
R_{\rm cert}\le R_{\rm core}/(1-\gamma).
\]
For $R_{\rm core}=0$ it gives $R_{\rm cert}=0$ and both FDPs are zero. If $R_{\rm core}>0$, the added prefix segment contains at most $R_{\rm cert}-R_{\rm core}$ nulls. Hence
\begin{align*}
\FDP_{\rm cert}
&=\frac{V_{\rm cert}}{R_{\rm cert}}
\le\frac{V_{\rm core}}{R_{\rm cert}}+
\frac{R_{\rm cert}-R_{\rm core}}{R_{\rm cert}}\\
&\le\frac{V_{\rm core}}{R_{\rm core}}+\gamma
=\FDP_{\rm core}+\gamma.
\end{align*}
Taking expectations proves $\FDR_{\rm cert}\le\FDR_{\rm core}+\gamma\le\alpha$. No independence of the core and its expansion, or of the core and its proposal, is required.
\end{proof}

\begin{proof}[Proof of Corollary~\ref{cor:cert-free}]
First $\lambda_{n,m}\to\alpha>0$ and the intrinsic floor satisfies
$r_0/m\le1/[\lambda_{n,m}(n+1)]+1/m\to0$, so eventually $r_0\le m$.
We show $h/n\to\tau$. Fix $\eta>0$ sufficiently small and put
$h_-=\lfloor(n+1)(\tau_m-3\eta)\rfloor$. For sufficiently large sizes $1\le h_-\le n$. In the beta-binomial mixture
$P\sim\mathrm{Beta}(h_-,n-h_-+1)$, $B\mid P\sim\mathrm{Binomial}(m,P)$, the order-statistic identity gives
\[
\Pbb(P>\tau_m-\eta)
=\Pbb\{\mathrm{Binomial}(n,\tau_m-\eta)\le h_--1\}
\le e^{-c_\eta n}.
\]
Conditional on $P\le\tau_m-\eta$, the upper binomial tail at $k=m\tau_m$ is at most $e^{-c_\eta m}$, decreasing the positive constant if necessary. These bounds follow from exponential Markov inequality and the Bernoulli moment generating function, optimized to give $\exp[-N\,\mathrm{kl}(x\Vert p)]$; the fixed mean gaps keep the divergence positive. Thus
\[
\epsilon_{h_-}(r_0)\le\Pbb(B>k)\le e^{-c_\eta n}+e^{-c_\eta m}<\delta_{n,m}
\]
eventually, by the slow-budget condition. The largest feasible boundary is at least $h_-$. Conversely, for every feasible $h$ and $r_0\le m$,
\[
\delta_{n,m}\ge\epsilon_h(r_0)
\ge\frac{\Ebb(B_h-k)_+}{m}
\ge\frac{h}{n+1}-\tau_m.
\]
Together these bounds imply $h/n\to\tau$.

Let $H_i=\1\{R_i^c>h\}$ and $Z_i=\1\{W_{Y,i}^c\ge\tau\}$. Their lower-set symmetric difference has size $|n-h-\sum_iZ_i|$, so $n^{-1}\sum_i|H_i-Z_i|\to_P0$. The original projection weights obey \eqref{eq:raw-l1}. Pointwise, for $q\in[0,1]$ and binary $H,Z$,
\[
|\max(q,H)-Z|\le|q-Z|+|H-Z|.
\]
Therefore the certification weights converge in average absolute error to the same population null labels. Repeating the uniform-tail argument of Theorem~\ref{thm:asymptotic} gives
\[
\sup_r\left|\frac{1+\sum_iw_i^{\rm cert}\1\{\bar S_i^c>s_{(r)}\}}{n+1}-N_\tau(r/m)\right|\to_P0.
\]
The difference introduced by the $n+1$ normalization is at most $1/(n+1)$. The core critical value is $\lambda_{n,m}r/m\to\alpha r/m$ uniformly, and its relative floor vanishes. The same strict/weak feasible-boundary argument proves $R_{\rm core}/m\to_P z^*$. Theorem~\ref{thm:asymptotic} proves $R_{\rm crBH}/m\to_P z^*$, and the pathwise inclusion in Theorem~\ref{thm:cert-finite} sandwiches $R_{\rm cert}/m$ between them. Finally the uniform true-null and true-positive approximation \eqref{eq:target-uniform} applies to every score prefix, including this certified one. Since $z^*>0$, the same division and boundedness argument yields
\[
\FDR_{\rm cert}\to N_\tau(z^*)/z^*=\alpha,\qquad
\Power_{\rm cert}\to A_\tau(z^*)/\tau.
\]
Thus the equality limit follows from the positive stable boundary and target approximation, not merely from the finite-sample upper bound.
\end{proof}

\section{Oracle Ordering and Model Approximation}\label{app:oracle}
Put $\eta_\tau(x)=\raProb(W_Y<\tau\mid X=x)$. Consider population rules
$d:\mathcal X\to[0,1]$ with deterministic limiting selection masses, and solve
\[
\max_d\raE[\eta_\tau(X)d(X)]
\quad\text{subject to}\quad
\raE[(1-\eta_\tau(X)-\alpha)d(X)]\le0.
\]
This class does not include unrestricted batch-level randomization of an entire
selection procedure under an average-FDR constraint.

\begin{proposition}[An oracle upper-level rule exists]
An optimal rule for this population problem is an upper level set of
$\eta_\tau$, with possible randomization on its threshold boundary.
\end{proposition}
\begin{proof}
For each fixed rejection mass $r\in[0,1]$, thresholding the largest values of
$\eta_\tau$ maximizes $T(r)=\raE[\eta_\tau(X)d(X)]$ among all rules with
$\raE d=r$. To see this, compare any such rule to an upper-quantile rule $d_r$:
for its threshold $c$, $(\eta_\tau-c)(d_r-d)\ge0$ pointwise, and the term
involving $c$ integrates to zero. Therefore $T(r)$ is the integral of the
largest $r$ fraction of posterior probabilities. It is continuous and
nondecreasing. Feasibility is $T(r)\ge(1-\alpha)r$, a closed condition on the
compact interval $[0,1]$. A maximizing feasible $r$ exists, and its upper-level
rule is optimal. This proof also covers ties, nonunique optima and limiting
multipliers without assuming a finite active Lagrange multiplier.
\end{proof}

A score preserving the ordering of $\eta_\tau$ is a sufficient oracle ordering.
Combined with Theorem~\ref{thm:asymptotic}, a positive stable boundary gives oracle
asymptotic power within the specified population rule class at the $\alpha$ frontier.  No universal
uniqueness or ``if and only if'' claim about selected sets is needed.

For model approximation, suppose $g$ is strictly increasing and
$\|S-g\circ\eta_\tau\|_\infty\le e$. If the actual score cutoff is $s$
and the oracle posterior cutoff is $c$, then
\[
\{S>s\}\mathbin\triangle\{\eta_\tau>c\}
\subseteq\{|g(\eta_\tau)-g(c)|\le e+|s-g(c)|\}.
\]
{If either policy randomizes on an atom at its threshold, its fractional decisions must also be compared. They agree outside the same closed band, but can disagree on a boundary atom even when the scores are exact. A vanishing-band rate therefore additionally requires compatible randomization or a no-atom/margin condition (Appendix~\ref{app:rebuttal-theory}).}
The absolute difference in true-positive mass is bounded by the probability of
this band, and the power difference by that probability divided by $\tau$.
A margin assumption can turn this into a rate, but only after accounting for
the cutoff displacement. Such assumptions are optional power refinements,
not hypotheses of the finite-sample FDR theorem.

\begingroup
\section{Additional theoretical clarifications}
\label{app:rebuttal-theory}

\subsection{Asymptotic equivalence of exact and scaled-step projection}
\begin{proposition}[Scaled-step projection has the same first-order limit]
\label{prop:rebuttal-step}
Let $q_r^\star$ be Theorem~\ref{thm:exact-weight}'s exact weights and $q_r^{\rm step}$ the mass-matched scaled-rank weights in Appendix~\ref{subsec:exact-step-ablation}.
Let $H$ be the hypergeometric count if $n\le m$, or the beta-binomial count if $n>m$, from the proof of Theorem~\ref{thm:exact-weight}, and let $v=\mathrm{Var}(H)$. Then
\[
\frac1n\sum_{r=1}^n|q_r^\star-q_r^{\rm step}|
\le \frac{2\sqrt v}{n}\longrightarrow0
\]
in the regime of Theorem~\ref{thm:asymptotic}. Theorem~\ref{thm:asymptotic}'s asymptotic rejection and power brackets transfer to the scaled-step rule. Under its stable positive boundary, its limiting FDR and power are identical; Corollary~\ref{cor:optimal-score} likewise transfers under its additional rule-class and oracle-ordering assumptions.
\end{proposition}
\begin{proof}
Write $a=nk/m=b+\theta$, where $b=\lfloor a\rfloor$ and $0\le\theta<1$. The exact weights are $q_r^\star=\mathbb P(H<r)$, with $\mathbb EH=a$. Let $J$ equal $b$ with probability $1-\theta$ and $b+1$ with probability $\theta$. The scaled-step weights satisfy $q_r^{\rm step}=\mathbb P(J<r)$. For any coupling of $H,J$, the sum of the absolute differences of their tail probabilities is at most $\mathbb E|H-J|$. Taking an independent coupling and inserting $a$ gives
\[
\sum_r|q_r^\star-q_r^{\rm step}|
\le \mathbb E|H-a|+\mathbb E|J-a|
\le\sqrt v+2\theta(1-\theta).
\]
For integer-valued $H$ of mean $b+\theta$, the pointwise inequality $(H-b)(H-b-1)\ge0$ gives $v\ge\theta(1-\theta)$. As $\theta(1-\theta)\le1/4$, we have $2\theta(1-\theta)\le\sqrt v$. The stated bound follows. Here
\[
v=\begin{cases}
nk(m-k)(m-n)/[m^2(m-1)],&n\le m,\\
\frac{nk(m-k)}{m^2}\,\frac{n+m}{m+1},&n>m,
\end{cases}
\]
and $\sqrt v/n\to0$ when $n,m\to\infty$ and $k/m\to\tau\in(0,1)$, without imposing a positive finite limit on $n/m$.
Both weighting rules have total mass $n(m-k)/m$. Thus, for every score threshold, their normalized weighted calibration tail functions differ by no more than the displayed average $L^1$ distance, uniformly over thresholds. This transfers Equation~\eqref{eq:raw-uniform}; the same BH step-up bracket argument as Appendix~\ref{app:asymptotic} then proves the conclusion.
\end{proof}

\subsection{Why all-one weights do not recover a positive fraction}
\begin{proposition}[Rank-agnostic score comparison]
\label{prop:rebuttal-ones}
Replace $q_i^\star$ by $1$ in Equation~\eqref{eq:p-det}, keeping the same adjusted BH rule. Under Theorem~\ref{thm:asymptotic}'s iid fixed-score regime and $\alpha<1-\tau$, its selection fraction and expected power converge to zero.
\end{proposition}
\begin{proof}
Let $C_j=\sum_{i=1}^n\1\{\bar S_i^c>\bar S_j^t\}$ and $p_j^{(1)}=(1+C_j)/(n+1)$. Independent randomized score ties ensure continuous population score ranks. Uniform empirical CDF convergence for calibration scores and uniform test score order-statistic convergence give
$D_{n,m}:=\max_{1\le r\le m}|p_{(r)}^{(1)}-r/m|\to_P0$.
Write $a_m=\alpha/(1-k/m)\to\alpha/(1-\tau)<1$.
If $R>0$ passes BH, then $p_{(R)}^{(1)}\le a_m R/m$; hence
$(1-a_m)R/m\le D_{n,m}$. Therefore $R/m\to_P0$. As $TP/k\le (R/m)/(k/m)$, realized power converges to zero; bounded convergence in probability yields expected power $\to0$. This says neither that the finite-sample selection is always empty nor that its finite-sample FDR is controlled.
\end{proof}

\subsection{Sufficient condition for a stable positive crossing}
\begin{proposition}[Monotone local null probability]
\label{prop:rebuttal-crossing}
Let $\nu(u)=\mathbb P(W_Y\ge\tau\mid U_S=u)$ have a nondecreasing version. Suppose $\nu(u)\le\alpha-\epsilon$ almost everywhere on $(0,b)$ for some $b,\epsilon>0$, and $1-\tau>\alpha$. Then $N_\tau(z)-\alpha z$ has a unique strictly positive sign-changing crossing $z^\star\in(b,1)$ and $z_<=z_\le=z^\star$.
\end{proposition}
\begin{proof}
The running average $F(z)=z^{-1}\int_0^z\nu(u)\,du$ is continuous and nondecreasing for $z>0$. It satisfies $F(b)\le\alpha-\epsilon$ and $F(1)=1-\tau>\alpha$, so a root exists. For any root $x>b$, the average of $\nu$ over $(b,x)$ is at least $\alpha+\epsilon b/(x-b)>\alpha$. Since $\nu$ is nondecreasing, all later intervals have local null probability strictly above $\alpha$, and no second root or plateau at $\alpha$ is possible. The required strict sign change follows. Randomized ties enter via $U_S,W_Y$; densities and differentiability are not required.
\end{proof}

\subsection{Sparse top-$k$ selection floors}
\noindent In the nontrivial branch $\alpha<\pi=(m-k)/m$, Equation~\eqref{eq:p-det} has $p_j\ge(1+n\pi)^{-1}$, so every nonempty raw rejection satisfies
\[
R\ge L_{\rm raw}:=\left\lceil\frac{m-k}{\alpha(1+n\pi)}\right\rceil .
\]
The Certified core has the intrinsic nonempty floor
$r_0=\lceil m/[(\alpha-\delta-\gamma)(n+1)]\rceil$.
For any procedure that outputs either $R=0$ or $R\ge L>k$, pathwise $\mathrm{FDP}\ge(1-k/L)\1\{R>0\}$. If that procedure controls FDR at level $\alpha$, then
\[
\mathrm{Power}\le \mathbb P(R>0)\le\min\{1,\alpha/(1-k/L)\}.
\]
This bound applies to Certified-crBH under Theorem~\ref{thm:cert-finite}; it does not confer a new fixed-$k$ guarantee on raw crBH.

\subsection{Explicit randomization at an oracle boundary}
For a posterior cutoff $c$, the oracle population rule may have a fractional boundary:
$d^\star(x)=\1\{\eta_\tau(x)>c\}+\rho\1\{\eta_\tau(x)=c\}$, where $\rho\in[0,1]$ is selected to obtain the target selection mass. For any competitor $d$ with the same mass, $(\eta_\tau-c)(d^\star-d)\ge0$ pointwise, proving the upper-level-set comparison.

When comparing a score threshold with the oracle, both rules must specify their behavior on their respective boundaries. If $\|S-g\circ\eta_\tau\|_\infty\le e$ and $s$ is the score cutoff, disagreement is confined to the \emph{closed} band
$\{|g(\eta_\tau)-g(c)|\le e+|s-g(c)|\}$.
An atom at the oracle threshold can produce a nonvanishing discrepancy when the rules randomize differently there; a vanishing-band power rate therefore also needs compatible boundary randomization or a suitable no-atom/margin condition. This refinement does not expand Corollary~\ref{cor:optimal-score}'s stated population rule class to unrestricted batch-level randomization.
\endgroup

\begingroup
\section{Calibrated baselines and additional experiments}
\label{app:new-evidence}
These evaluations are newly generated and not replays of historical model checkpoints. FDR is mean per-trial FDP, defined as zero for an empty selection; power is mean $TP/k$. Conditional Monte Carlo intervals do not include model-refitting or new-population variation. All negative and zero-discovery settings remain part of the evidence.

\subsection{Learn-then-Test comparison on controlled data}
The frozen synthetic RankNet uses $m=100$, $k=10$, $\alpha=.10$ and two fixed noise levels. LTT obtains $B/100$ disjoint fully ranked calibration lists, whereas \crBH{} uses the same $B$ labels in one rank-labeled pool. Each configuration has 300 paired trials, with LTT confidence parameter $.05$.
\begin{table}[h]
\centering\small
\caption{Synthetic LTT comparison. Each cell reports empirical FDR / power.}
\label{tab:rebuttal-ltt-syn}
\begin{tabular}{ccccc}
\toprule
Noise & Calibration $B$ & Raw \crBH{} & Certified & LTT\\
\midrule
.20 & 5,000  & .0890 / .5620 & .0090 / .2870 & .0000 / .0000\\
.20 & 20,000 & .0918 / .5760 & .0229 / .3017 & .0108 / .2817\\
.20 & 50,000 & .0849 / .5590 & .0143 / .2810 & .0384 / .4380\\
.35 & 5,000  & .0911 / .4123 & .0175 / .1843 & .0000 / .0000\\
.35 & 20,000 & .0929 / .4020 & .0231 / .1970 & .0222 / .1283\\
.35 & 50,000 & .0858 / .3893 & .0223 / .1777 & .0337 / .2433\\
\bottomrule
\end{tabular}
\end{table}
At noise $.20$ and $B=50{,}000$, the paired raw-minus-LTT power difference is $.1210$ (95\% Monte Carlo interval $[.0978,.1442]$), with higher empirical FDR for raw. LTT outperforms Certified in power at this budget. Their guarantee types differ.

\subsection{Yahoo! Learning to Rank}
Yahoo Set 1 contains 13,045 model-training queries, 3,794 LTT calibration queries, and 5,045 evaluation queries under the pre-specified rule $K\ge10$. All methods share one frozen pairwise ranker and a common evaluation test subset. LTT calibrates on separate historical queries; \crBH{} receives ranks for a labeled subset of the current query. This is a matched-test-pool empirical comparison, not an identical-label-interface experiment. Test subsets contain 5--65 documents with $k=1$--13. Five discrete relevance grades produce many outcome ties, independently randomized across methods by shared tie labels.
\begin{table}[h]
\centering\small
\caption{Yahoo Set 1, five pre-specified split seeds. Repeated observations are averaged within query before aggregating over 5,045 distinct evaluation queries.}
\label{tab:rebuttal-yahoo}
\begin{tabular}{llrrr}
\toprule
$\alpha$ & Method & FDR & Power & Nonempty \\
\midrule
.30 & LTT & .278773 & .184915 & .569356\\
.30 & Raw \crBH{} & .121141 & .115501 & .172725\\
.30 & Certified & .043369 & .036981 & .063310\\
.10 & LTT & .075246 & .091370 & .258236\\
.10 & Raw \crBH{} & .000830 & .000925 & .001189\\
.10 & Certified & .000054 & .000061 & .000079\\
\bottomrule
\end{tabular}
\end{table}
LTT has higher power in every pre-specified Yahoo summary. At $\alpha=.30$ the paired five-seed raw-minus-LTT power difference is $-.069414$ (95\% query-level interval $[-.075745,-.063084]$). At $\alpha=.10$, raw and Certified almost always abstain. Independent checks found valid randomized outcome and score ties, correct projection weights, and matching BH selections. Low marginal FDR accompanies abstention: at $\alpha=.30$ raw nonempty rate is $.172725$, while mean FDP conditional on a nonempty set is about $.701$. On the main split 3,711 of 5,045 queries have $k<L_{\rm raw}$; 74.1\% have a relevance tie at the top-$k$ boundary. All evaluated pairs have $n=m$ or $n=m-1$, for which exact and mass-matched step weights coincide. These short, query-dependent pools are not a test of the large-pool iid asymptotic theory.

\subsection{Additional patient-disjoint MIMIC-IV evaluation}
The patient-disjoint MIMIC-IV v3.1 protocol retains one earliest 24-hour-eligible ICU stay per patient, yielding 54,551 distinct patients. Fixed training uses 32,731 patients; 1,000 paired resamplings divide the remainder into 10,910 calibration and 10,910 test patients. A frozen RankNet uses 738 first-day features, train-only encoder/scaler, event/store-time cutoffs and an ongoing-infusion correction that excludes future totals/durations. The outcome is continuous remaining ICU LOS, with $k=5,455$, $\alpha=.10$, and Certified $\delta=\gamma=.005$.
\begin{table}[h]
\centering\small
\caption{Patient-disjoint MIMIC-IV experiment, 1,000 paired trials.}
\label{tab:rebuttal-mimic}
\begin{tabular}{lrrrr}
\toprule
Method & FDR & Power & Mean selected & Mean true positive\\
\midrule
Model top-$k$ & .268071 & .731929 & 5455.0 & 3992.7\\
Raw \crBH{} & .099874 & .330317 & 2003.3 & 1801.9\\
Certified & .083190 & .264980 & 1578.1 & 1445.5\\
\bottomrule
\end{tabular}
\end{table}
Raw and Certified are nonempty in every trial. Conditional 95\% Monte Carlo FDR intervals are $[.099271,.100477]$ and $[.082603,.083777]$, respectively. The raw interval includes $.10$; we therefore say near-nominal empirical FDR. This is additional validation with a revised cohort and new model, not exact reproduction of the original table, and does not establish clinical benefit.

\subsection{Measured biological activity and score quality}
Two eligible CARA measured functional EC50 assays, CHEMBL1614064 and CHEMBL1794426, show weak raw recovery with frozen RankNet scores (.0011--.0087 in the original protocol). A post-hoc supplementary baseline fits one fixed ECFP (radius 2, 1,024 bits) plus XGBoost model per assay, without hyperparameter search, on the same partitions.
\begin{table}[h]
\centering\small
\caption{CARA fixed XGBoost baseline at $\alpha=.10$, reporting empirical FDR / power.}
\label{tab:rebuttal-cara}
\begin{tabular}{lrrr}
\toprule
Assay & $(n,m,k)$ & Raw \crBH{} & Certified\\
\midrule
CHEMBL1614064 & $(575,575,29)$ & .02085 / .01035 & .00139 / .00081\\
CHEMBL1614064 & $(575,575,58)$ & .04793 / .02983 & .01628 / .01058\\
CHEMBL1794426 & $(375,375,19)$ & .03013 / .02737 & .00156 / .00140\\
CHEMBL1794426 & $(375,375,38)$ & .04289 / .03518 & .02691 / .02140\\
\bottomrule
\end{tabular}
\end{table}
In the separately marked exploratory $m=100,k=10$ setting with maximum available calibration sizes, raw power increases from $.0480$ to $.0983$ on CHEMBL1614064 and from $.0180$ to $.0970$ on CHEMBL1794426 relative to the fixed RankNets. These paired comparisons support the role of score quality; the selection-size floor remains unchanged by the score model. Recovery is still modest.

\subsection{Sparse $k$, reproducibility and target assumptions}
A synthetic 36-configuration study (1,000 trials per configuration) examines $m=200/1000$, $k=1,5,\lceil.05m\rceil$, $n/m=.5,1,4$ and two fixed noise levels. Raw empirical FDR ranges from 0 to $.100365$ (MCSE $.002739$ at its maximum), and Certified from 0 to $.033641$. At noise $.20,m=1000,n=4000$, raw power rises from $.031$ at $k=1$ to $.68642$ at $k=50$; Certified rises from $.014$ to $.46660$. This is empirical evidence, not a fixed-$k$ theorem.

\paragraph{Historical-protocol qualifications.}
ESOL's reported 564/225/339 split uses Morgan-only features; recovered source indicates radius 2, 1,024 bits and $k=100$, but the complete original model/split lineage is not verified. Yummly28K's fixed hidden-anchor ingredient-distance target is semi-synthetic, with historical TF-IDF fitted over all texts. The additional MIMIC study has a patient-disjoint audit but does not recreate the original checkpoint. Restricted MIMIC individual records and licensed Yahoo raw data cannot be redistributed. Random split construction and retrospective timestamps do not by themselves prove an iid population or clinical deployment guarantee.
\endgroup

\section{Additional benchmark figures}
\begin{figure}[!htbp]
    \centering
    \includegraphics[width=\linewidth]{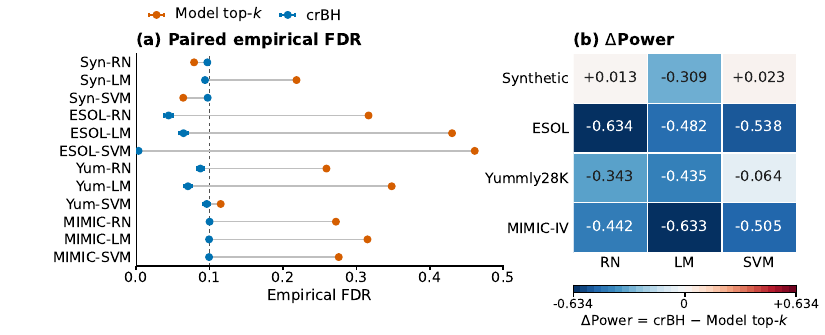}
    \caption{\textbf{Model top-$k$ versus \crBH{} on the same 1,000 locked trials per configuration.} (a) Paired empirical FDR with $\pm1.96$ MCSE bars; connectors link configurations and the dotted line marks $\alpha=0.1$. (b) Signed power difference, \crBH{} minus model top-$k$, on a zero-centered color scale. Model top-$k$ returns $k$ items without an FDR guarantee, so read power with panel (a). Syn/Yum/MIMIC denote Synthetic/Yummly28K/MIMIC-IV; RN/LM/SVM denote RankNet/LambdaMART/RankSVM.}
    \label{fig:model-topk-vs-crbh}
\end{figure}

\end{document}